\documentclass[]{damo}

\usepackage{wrapfig}
\usepackage{tabularx}
\usepackage{textcomp}
\usepackage{stfloats}
\usepackage{url}
\usepackage{verbatim}
\usepackage{graphicx}
\usepackage{titlesec}
\usepackage{tocloft}
\usepackage{adjustbox}
\usepackage{multirow}
\usepackage{pifont}
\usepackage{tikz}
\usepackage{comment}
\usepackage{amsmath,amssymb} 
\usepackage{colortbl}  
\usepackage{color}
\usepackage{booktabs} 
\usepackage{hyperref}
\usepackage{graphicx}    
\usepackage{subcaption} 
\usepackage{booktabs}
\usepackage{amsmath} 
\usepackage{multirow} 
\usepackage{booktabs} 
\usepackage{subcaption} 
\RequirePackage{xspace}
\makeatletter
\DeclareRobustCommand\onedot{\futurelet\@let@token\@onedot}
\def\@onedot{\ifx\@let@token.\else.\null\fi\xspace}

\makeatother

\usepackage{makecell}

\definecolor{adptorange}{RGB}{248, 205, 172}
\definecolor{cmpblue}{RGB}{189, 215, 238}
\definecolor{cmpblue}{RGB}{189, 215, 238}

\definecolor{our_red}{RGB}{232,157,160}
\definecolor{our_blue}{RGB}{136,206,230}
\definecolor{our_orange}{RGB}{246,200,168}
\definecolor{our_green}{RGB}{178,211,164}

\definecolor{attn_code0}{RGB}{247,215,200}
\definecolor{attn_code1}{RGB}{238,169,139}
\definecolor{mlp_code0}{RGB}{204,201,221}
\definecolor{mlp_code1}{RGB}{102,95,153}

\definecolor{token_blue}{RGB}{84, 120, 140}

\definecolor{myMagenta}{rgb}{0.9,0,0.4}

\usepackage{pifont}       
\usepackage{bbding}       
\usepackage{fontawesome}
\usepackage{xspace}

\usepackage{float}

\newlength\savewidth

\newcolumntype{x}[1]{>{\centering\arraybackslash}p{#1pt}}
\newcolumntype{y}[1]{>{\raggedright\arraybackslash}p{#1pt}}
\newcolumntype{z}[1]{>{\raggedleft\arraybackslash}p{#1pt}}

\renewcommand{\paragraph}[1]{\vspace{1mm}\noindent\textbf{#1}}
\usepackage{colortbl}
\usepackage{xcolor}
\usepackage{wrapfig}

\renewcommand{\paragraph}[1]{\vspace{1.25mm}\noindent\textbf{#1}}

\usepackage{algorithm}
\usepackage{listings}

\definecolor{codeblue}{rgb}{0.25, 0.5, 0.5}
\definecolor{codekw}{rgb}{0.35, 0.35, 0.75}
\lstdefinestyle{Pytorch}{
    language = Python,
    backgroundcolor = \color{white},
    basicstyle = \fontsize{9pt}{8pt}\selectfont\ttfamily\bfseries,
    columns = fullflexible,
    aboveskip=1pt,
    belowskip=1pt,
    breaklines = true,
    captionpos = b,
    commentstyle = \color{codeblue},
    keywordstyle = \color{codekw},
}

\definecolor{green}{HTML}{009000}
\definecolor{red}{HTML}{ea4335}

\title{Biomimetic Dual-modality Tactile Simulation Bridging Cross-Sensor Tactile Perception}
\author[1*\dagger]{Zhengxue Cheng}
\author[1\dagger]{Keyu Wang}
\author[1]{Ying Liang}
\author[1]{Yunhao Zeng}
\author[2]{Hengdi Zhang}
\author[1]{Li Song}
\author[1]{Zhengchun Peng}
\author[1]{Wenjun Zhang}
\affiliation[1]{Department of Information Science and Electronic Engineering, Shanghai Jiao Tong University, Shanghai 200240, China.}
\affiliation[2]{Paxini Technology, Shenzhen, Guangdong, 518102, China.}
\contribution[*]{Corresponding author}

\contribution[\dagger]{These authors contributed equally to this work.}
\abstract{Touch serves as a critical gateway to the physical environment, driving rapid advances in tactile sensing. However, heterogeneity in sensing mechanisms, taxel layouts, spatial resolutions, and sampling rates prevents standardized signal acquisition, hindering unified tactile representations and widespread application. Here, we present \textbf{TacDuo}, a cross-sensor bimodal framework that synchronously simulates force- and vision-based tactile signals, mirroring the fast- and slow-adapting mechanoreceptors of human skin. TacDuo reproduces real-world tactile signals with high fidelity and scales to 16,000 parallel environments on a single GPU, improving throughput by 4--35\ensuremath{\times} over prior simulators. Using synchronized force--vision data, we further develop TacSR, a generative model that achieves 320$\times$ super-resolution from sparse force inputs. Across a six-task benchmark, we show that vision-based signals excel at appearance-related tasks, force-based signals favor contact dynamics, while multimodal tactile fusion provides full benefits in contact-rich tasks. This work establishes a scalable path toward standardized tactile intelligence across diverse hardware.}

\date{\today}
\code{https://github.com/readerek/TacDuo}
\homepage{https://readerek.github.io/TacDuo/}
\correspondence{\email{zxcheng@sjtu.edu.cn}}

\begin{document}
\thispagestyle{firstheader}
\maketitle
\pagestyle{empty}
\section{Introduction}


Tactile sensing is essential for dexterous manipulation. This is evidenced by one experiment in which anesthetizing the skin of volunteers' hands significantly impairs grasp stability~\citep{westling1984_1}. Tactile perception provides direct access to physical interaction signals that are difficult to infer from vision alone, including contact geometry, surface texture, pressure distribution, slip, and force-induced dynamics~\citep{luo2017_2}. For robots operating in contact-rich environments, these signals are indispensable for manipulation under visual occlusion, material-aware interaction, and precise force regulation~\citep{suresh2024_3}. Their importance has driven a proliferation of tactile sensors, ranging from high-resolution optical tactile sensors~\citep{yuan2017_4} to sparse taxel arrays based on magnetic, piezoresistive or capacitive principles~\citep{lee2024_5,agarwal2025_6,wu2018_7}. These advances have enabled the integration of tactile feedback into reinforcement learning, robotic manipulation policies, and vision-language-action models~\citep{yin2025_8,ye2026_9,cheng2026_10,huang2025_11}. Tactile time series have even been encoded as spikes for rapid classification and as language prompts for semantic reasoning~\citep{sun2026spike}. \textbf{However, the bottleneck to scaling tactile intelligence has shifted from the sensors themselves to the acquisition of tactile data.} Real-world tactile collection remains costly and difficult to scale because tactile data are highly local and interaction-dependent. Small variations in contact pose, normal force, shear, indentation depth, and surface condition can produce large changes in sensor response~\citep{lampinen2024_12}. Acquiring large-scale, diverse, and precisely aligned multimodal tactile datasets is therefore impractical by physical collection alone. The success of tactile hardware has made this problem worse rather than better, since each new sensing principle adds a new signal format that must be learned and benchmarked from scratch.

\begin{figure}[!htb]
  \centering
  \includegraphics[width=\linewidth]{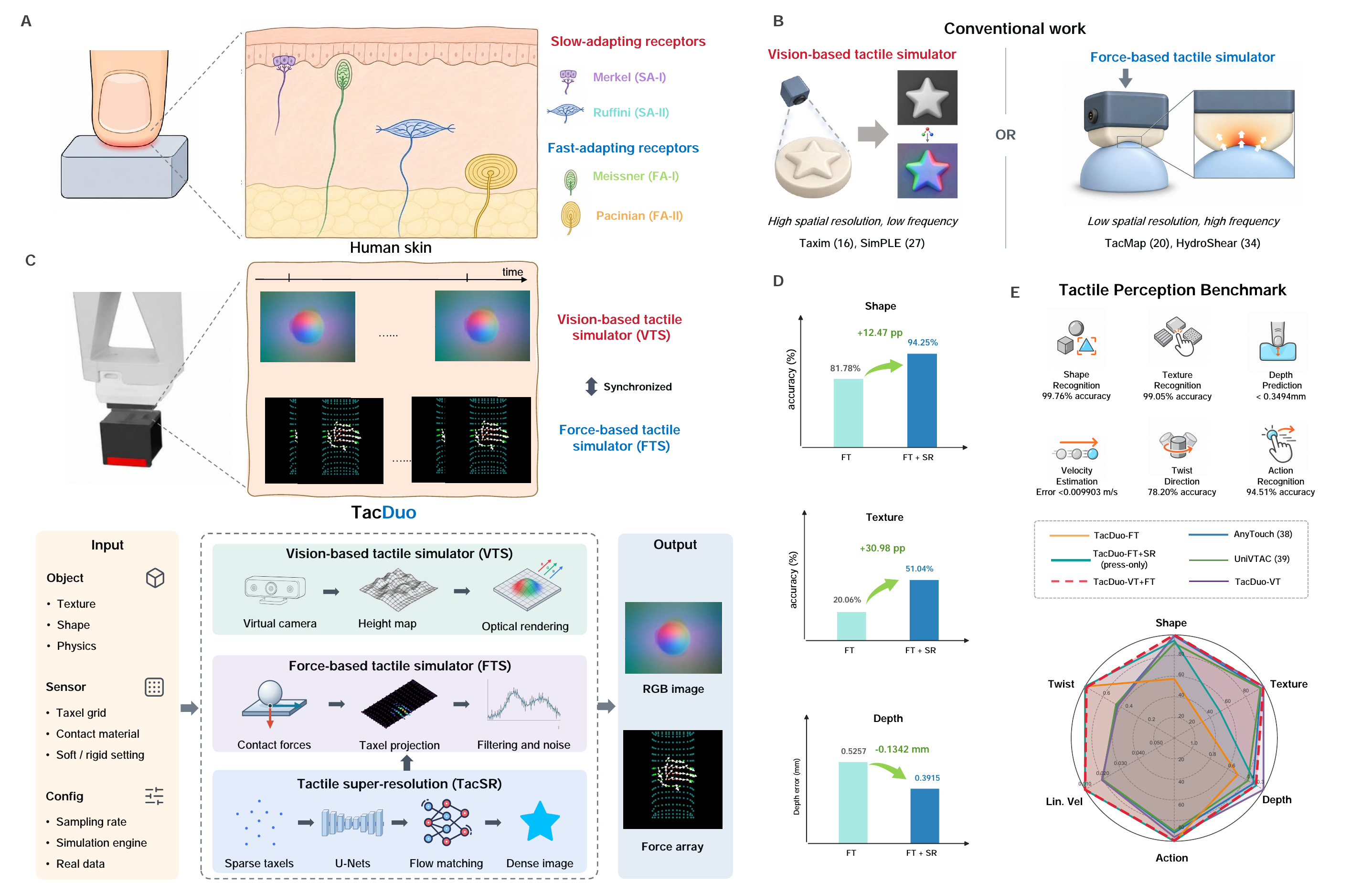}
  \caption{\textbf{TacDuo}: A biomimetic dual-modality simulation system.
    \textbf{(A)} Human skin contains four types of mechanoreceptors with slowly adapting (SA) or fast adapting (FA) responses.
    \textbf{(B)} Vision-based tactile simulators (VTS), such as Taxim~\citep{si2022_15} and SimPLE~\citep{bauza2024_26}, generate high-resolution tactile images at lower sampling rates. Force-based tactile simulators (FTS), such as TacMap~\citep{su2026_19} and HydroShear~\citep{dang2026_33}, generate force measurements on sparser taxel arrays at higher sampling rates.
    \textbf{(C)} The TacDuo framework takes sensor and object configurations as inputs and uses physics-based simulation to generate synchronized vision- and force-based tactile outputs from the same physical interaction.
    \textbf{(D)} TacSR reconstructs dense tactile images from sparse taxels, increasing spatial sampling density by approximately $320\times$ and improving shape and texture recognition and depth estimation.
    \textbf{(E)} The benchmark compares TacDuo with AnyTouch~\citep{feng2025_37} and UniVTAC~\citep{chen2026_38} across six tasks.}
  \label{fig:1}
\end{figure}

Tactile simulation opens a path toward generating reproducible interactions and conducting systematic evaluation under controlled geometric and mechanical conditions~\citep{ding2021_13}. A growing number of simulation platforms have emerged, including TACTO~\citep{wang2022_14}, Taxim~\citep{si2022_15}, FOTS~\citep{zhao2024_16}, TacSL~\citep{akinola2025_17}, TacEX~\citep{nguyen2024_18}, TacMap~\citep{su2026_19}, Tactile Genesis~\citep{chung2026_20}, SimTac~\citep{zhang2026_21}, TacFlex~\citep{zhang2025_22}, Taccel~\citep{li2025_23}, DiffTactile~\citep{si2024_24}, SimPLE~\citep{bauza2024_26}. Table~S1 compares TacDuo with representative tactile simulators. Beyond tactile data rendering, Xu et~al.~\citep{xu2023_25} developed a differentiable simulator for dense normal and shear force fields, enabling zero-shot transfer to precision peg insertion. SimPLE~\citep{bauza2024_26} learned visuotactile object localization from simulated observations and integrated it with task-aware grasping and regrasp planning for precise real-world placement. Simulation-trained policies have also enabled whole-body manipulation using compliant pressure-sensing skin, including demonstrations with only proprioceptive and tactile feedback~\citep{barreiros2025_27}. In the lifting and rotation task, simulation examine that curriculum design influenced learning more than the availability of three-dimensional force feedback~\citep{ojaghi2025_28}. Zero-shot sim-to-real transfer in the insertion task has also been validated with dense three-axis magnet-based readings~\citep{han2026_32}. Individually, these systems are faithful within their own sensor families. Collectively, they do not compose. \textbf{The obstacle is heterogeneity}. Sensors differ in sensing principle, taxel layout and density, and spatial resolution and sampling rate, so their outputs are not directly comparable. This heterogeneity has driven simulation toward specialization, most visibly along two largely separate routes (Fig.~\ref{fig:1}B). Vision-based tactile simulators (VTS), such as Taxim~\citep{si2022_15} and SimPLE~\citep{bauza2024_26}, render detailed contact geometry and surface deformation, whereas force-based tactile simulators (FTS), such as TacMap~\citep{su2026_19} and HydroShear~\citep{dang2026_33}, map normal and tangential contact forces from irregular contact points onto sensor taxels. Each route is internally consistent, but the two are mutually untranslatable, such that the same physical contact yields two output formats that cannot be aligned, compared, or jointly learned. Without a shared signal representation, the field can establish neither a unified standard nor reproducible baselines, and each study must build its own evaluation. Knowledge in tactile perception therefore cannot accumulate.

Biological touch indicates that this fragmentation is not inevitable. Human skin does not rely on a single homogeneous sensory channel (Fig.~\ref{fig:1}A). In glabrous skin, low-threshold mechanoreceptive afferents partition the tactile stream along two axes: adaptation dynamics and receptive-field scale to build the four classical classes, Merkel (SA-I), Ruffini (SA-II), Meissner (FA-I), and Pacinian (FA-II). Functionally, slowly adapting afferents sustain firing under maintained deformation and thus report the current state of contact, whereas fast adapting afferents respond to transient mechanical change and thus report events such as contact onset, slip, and vibration~\citep{saal2014_29,scheibert2009_30,connor1992_31}. But this separation occurs at the level of sensing elements, not of representation: a single natural contact excites several populations at once, and object properties are recovered by decoding their joint response. Division on the receptor side therefore does not license division on the representation side and multi channels are measured by different cells but must be interpreted together. Current tactile hardware reproduces these axes separately, without a shared substrate that could reunite them.

Here we present \textbf{TacDuo}, a biomimetic tactile simulation framework that unifies vision-based and force-based simulation within a single system, inspired by the fast-adapting (FA) and slow-adapting (SA) coding of human skin (Fig.~\ref{fig:1}C). By synchronizing both modalities under the same contact conditions, TacDuo provides a scalable platform for standardized evaluation of tactile perception. The GPU-parallel FTS supports over 16,000 environments with up to five 239-taxel sensors per environment on a single GPU. It improves throughput by $4\times$--$35\times$ over previous tactile simulators. Leveraging the well-synchronized paired dual-modality tactile data generation capability of TacDuo, we further introduce TacSR, a flow-matching model that reconstructs dense tactile images from sparse force measurements (Fig.~\ref{fig:1}D). TacSR maps three-axis measurements from 239 taxels to $240\times320$ tactile images, yielding approximately $320\times$ scales. Compared with force-tactile input alone, the reconstructed tactile image improves shape and texture recognition by 12.46\% and 30.98\%, respectively, and reduces depth-estimation RMSE by 0.1342~mm. This enables richer spatial perception without modifying the sensor hardware, paving a new way of ``data-driven computational tactile'' for low-cost sparse-taxel sensors. We construct a synchronized dataset comprising 1.51 million frames (332~GB) and establish a benchmark spanning six tactile perception tasks in Fig.~\ref{fig:1}E. The benchmark demonstrates that different tactile signals exhibit distinct task preferences. Visual-tactile signals perform better on appearance-related tasks (shape, texture and depth recognition), while force-tactile signals are particularly effective for dynamics estimation (action, linear velocity and twist estimation). Combining visual- and force-tactile signals improves selected tasks, with benefits that depend on the perceptual objective and interaction setting. The overall performance of fused two modalities on controlled single-action dataset yields shape recognition (99.76\% accuracy), texture recognition (99.05\% accuracy) and depth prediction (0.3494~mm accuracy), action recognition (94.51\% accuracy), linear velocity estimation (0.009903~m/s), and twist direction classification (78.20\% accuracy). These results also demonstrate the distinct contributions of spatial contact structure and temporal force dynamics to tactile perception. By integrating vision-based tactile sensing with force-based tactile sensing, our work provides a viable path toward the standardization of tactile intelligence.

\section{Results}

We evaluate \textbf{TacDuo} across 4 key aspects:

\textbf{Accuracy}: Quantitative accuracy is evaluated in terms of net force, normal force and net-force rate metrics. Qualitative comparisons are assessed under different conditions, including contact with objects of various sizes, shapes, and textures, as well as different contact positions, postures, and motions.

\textbf{Efficiency}: We evaluate the runtime throughput, GPU memory footprint, and scalability of \textbf{TacDuo} to characterize its computational efficiency, which is critical for large-scale, real-time tactile simulations requiring extensive iterative updates.

\textbf{Functionality}: Our \textbf{TacDuo} also support a super-resolution model trained on large-scale simulated data pairs. We adopt it to vanilla force-based tactile data to enhance the spatial resolution.

\textbf{Benchmark}: We construct a comprehensive dataset and compare visual-tactile, force-tactile, and fused representations across multiple tasks, to illustrate the types of tactile information required for different tactile perception tasks.

\subsection{Accuracy Evaluation}

\begin{figure}[!htb]
\centering
\includegraphics[width=\linewidth]{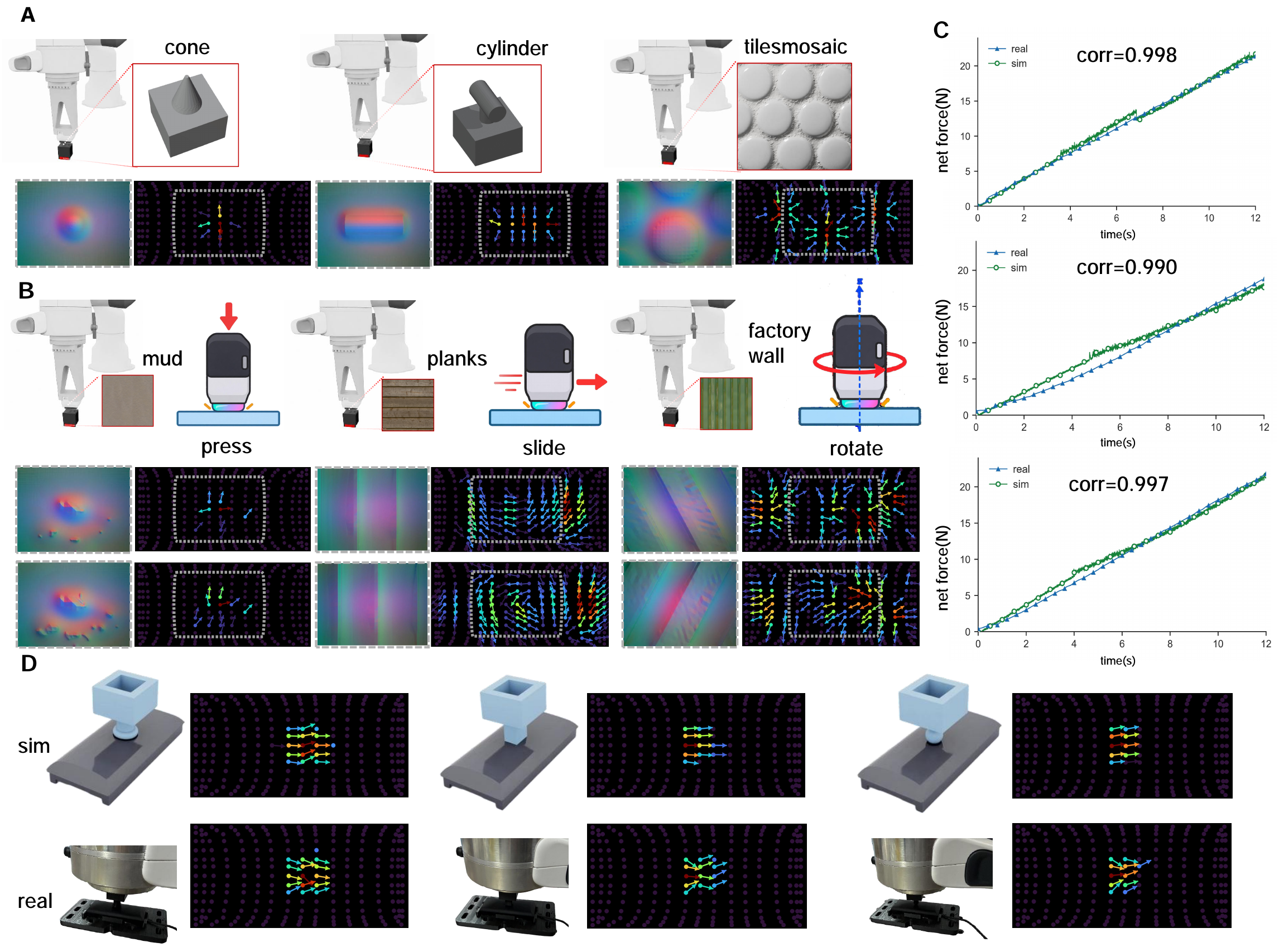}
\caption{\textbf{Qualitative tactile rendering and sim-to-real force alignment in TacDuo.} \textbf{(A)} Simulated force maps and vision-based tactile images for objects with different geometries and texture. \textbf{(B)} Tactile responses generated under press, slide, and rotate interactions. \textbf{(C)} Simulated and real net force traces under matched constant-speed pressing. Simulated and measured net forces show a strong linear correlation in all three trials (correlation coefficients of 0.998, 0.990, and 0.997, from top to bottom). \textbf{(D)} Simulated and real force maps during sliding with objects of different shapes. The simulated force distributions closely match the spatial patterns of the measured forces across the three object shapes.}\label{fig:2}
\end{figure}

We evaluate the force-domain fidelity of \textbf{TacDuo} through comparisons of resultant-force trajectories and spatial force responses between simulation and real experiments (Fig.~\ref{fig:2}A-D).

Evaluation design. We conduct two experiments. First, we compare real recordings of a sensor pressing on a flat surface with simulation recordings of the same configuration. Each simulation uses a constant pressing speed calibrated to the corresponding real force trace. Second, we compare the force maps between simulation and real world using different shape objects the slide on the sensor.

Metrics. We assess resultant-force agreement using root-mean-square error (RMSE) and correlation coefficient, calculated at common time points. We visually assess spatial agreement through the locations of normal-force and the directions of tangential-force.

Results. \textbf{TacDuo} reproduce the increasing resultant-force magnitudes similiar to the real recordings (Fig.~\ref{fig:2}C). From top to bottom, the three comparisons yield \textbf{RMSEs of 0.44, 0.99 and 0.64 N (resultant-force range from 0 -25N) and correlations of 0.998, 0.990 and 0.997}, respectively. The representative force maps show similar normal-force contact regions and broadly aligned tangential-force directions (Fig.~\ref{fig:2}D).

\subsection{Efficiency Evaluation}

\emph{Metrics.} We evaluate the scalability of the \textbf{TacDuo} force-taxel simulator using three complementary metrics: total GPU memory usage, full-loop update rate, and effective environment throughput. Each measured update consists of one IsaacSim simulation step followed by one vectorized \textbf{TacDuo} readout. We use the native sensor layout of 239 taxels, with a median taxel spacing of 1.78~mm, and vary the number of parallel environments from 512 to 16,384, the number of supplied contact points per sensor from 1 to 16, and the number of sensors per environment from one to five. We additionally evaluate the one-sensor configuration with stochastic sensor noise enabled. Full-loop FPS denotes the number of complete simulation-and-readout updates per second, and effective environment throughput is calculated as the full-loop FPS multiplied by the number of parallel environments. All the measurements were obtained on an NVIDIA RTX A6000 GPU. Synthetic PhysX-like contact buffers are supplied to the readout to evaluate its scaling behaviour under controlled contact loads.

\begin{figure}[!htb]
\centering
\includegraphics[width=.99\linewidth]{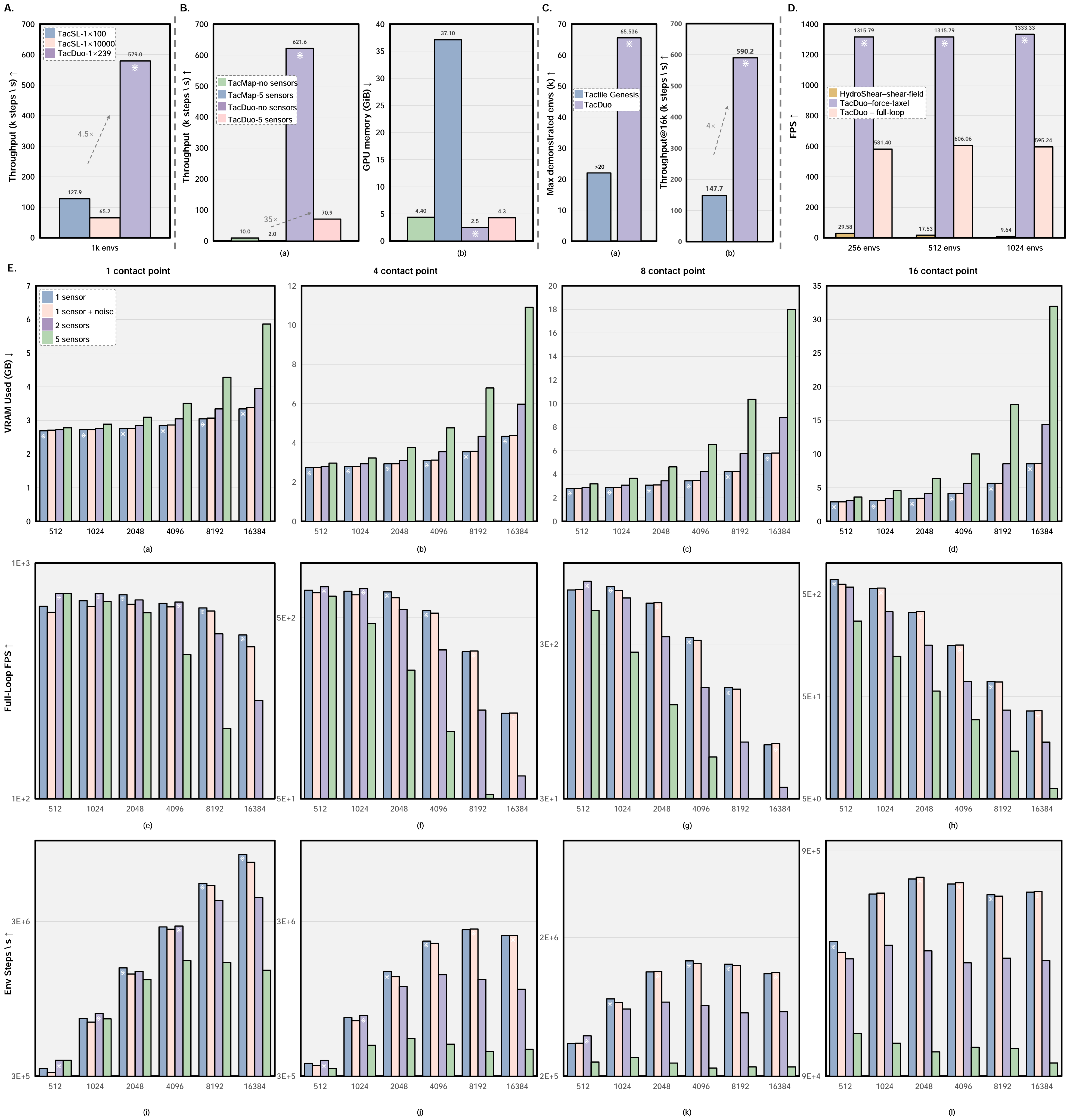}
\caption{\textbf{Efficiency and scalability of the TacDuo force-taxel sensor.} \textbf{(A)} Effective environment throughput relative to TacSL at 1,024 environments; settings indicate sensors \(\times\) taxels. \textbf{(B)} Simulation throughput and GPU memory relative to TacMap for no-sensor and five-sensor settings at 1,024 environments. \textbf{(C)} Maximum demonstrated environment count and one-sensor throughput at 16,384 environments relative to Tactile Genesis. \textbf{(D)} HydroShear shear-field FPS and TacDuo force-taxel readout and full-loop FPS at 256--1,024 environments. TacDuo tactile configurations use the native 239-taxel layout and an NVIDIA RTX A6000 GPU; panels (A)--(C) use 16 supplied contact points per sensor, whereas panel (D) uses one. \textbf{(E)} GPU memory (top), full-loop FPS (middle), and effective environment throughput (bottom) across environment counts and 1, 4, 8, or 16 supplied contacts per sensor; bars denote one sensor, one sensor with stochastic noise, two sensors, and five sensors.}\label{fig:3}
\end{figure}

\emph{Comparison with prior simulators.} Figure~3A--D compares \textbf{TacDuo} with representative tactile simulators using their reported efficiency metrics. Since the systems cannot be fully identical in hardware and software, we try to standardized the sensor settings as much as possible and cited the original data for a relatively fair comparison. At 1,024 environments, one \textbf{TacDuo} sensor achieves 579.0\(\times 10^{3}\) environment steps per second, equivalent to 4.5\(\times\) the throughput of TacSL~\citep{akinola2025_17} (Fig.~\ref{fig:3}A). In the five-sensor setting, \textbf{TacDuo} delivers approximately \(35 \times\) the throughput of TacMap while using 4.36~GiB instead of 37.1~GiB of GPU memory~\citep{su2026_19} (Fig.~\ref{fig:3}B). At 16,384 environments, \textbf{TacDuo} reaches 590.2K steps per second, approximately \(4 \times\) the throughput of the Tactile Genesis Kinematic Taxel~\citep{chung2026_20} (Fig.~\ref{fig:3}C). \textbf{TacDuo} also demonstrates scalability to 65,536 environments, whereas Tactile Genesis reports a system-level scale of more than 20,000 environments. Compared with HydroShear, \textbf{TacDuo} maintains 581.40--606.06 full-loop FPS and more than 1,300 force-taxel readouts per second across 256--1,024 environments, versus 9.64--29.58 shear-field FPS~\citep{dang2026_33} (Fig.~\ref{fig:3}D). Overall, the comparisons in Fig.~\ref{fig:3}A--D show that \textbf{TacDuo delivers} \(4 \times\)\textbf{-}\(35 \times\) \textbf{throughput of prior simulators.}

\emph{Scaling behaviour.} As shown in Fig.~\ref{fig:3}E, \textbf{TacDuo} successfully executes every tested configuration up to 16,384 parallel environments. Under the most demanding setting of 16 contact points per sensor, one native sensor uses 8.54~GiB of GPU memory and achieves 36.02 full-loop FPS, corresponding to 590.2\(\times 10^{3}\) effective environment steps per second. Enabling the stochastic noise model yields 36.21~FPS and 593.3\(\times 10^{3}\) environment steps per second with 8.59~GiB of memory. The small throughput difference is within measurement variation, indicating no measurable noise-processing bottleneck. Increasing the sensor count has a substantially larger effect: two sensors achieve 17.90~FPS using 14.39~GiB, whereas five sensors achieve 6.29~FPS using 31.95~GiB. These results identify the vectorized contact-to-taxel computation across sensors, rather than the stochastic noise operation, as the dominant scaling cost.

\subsection{Super Resolution for Force-based Tactile Signal}

\begin{figure}[!htb]
\centering
\includegraphics[width=\linewidth]{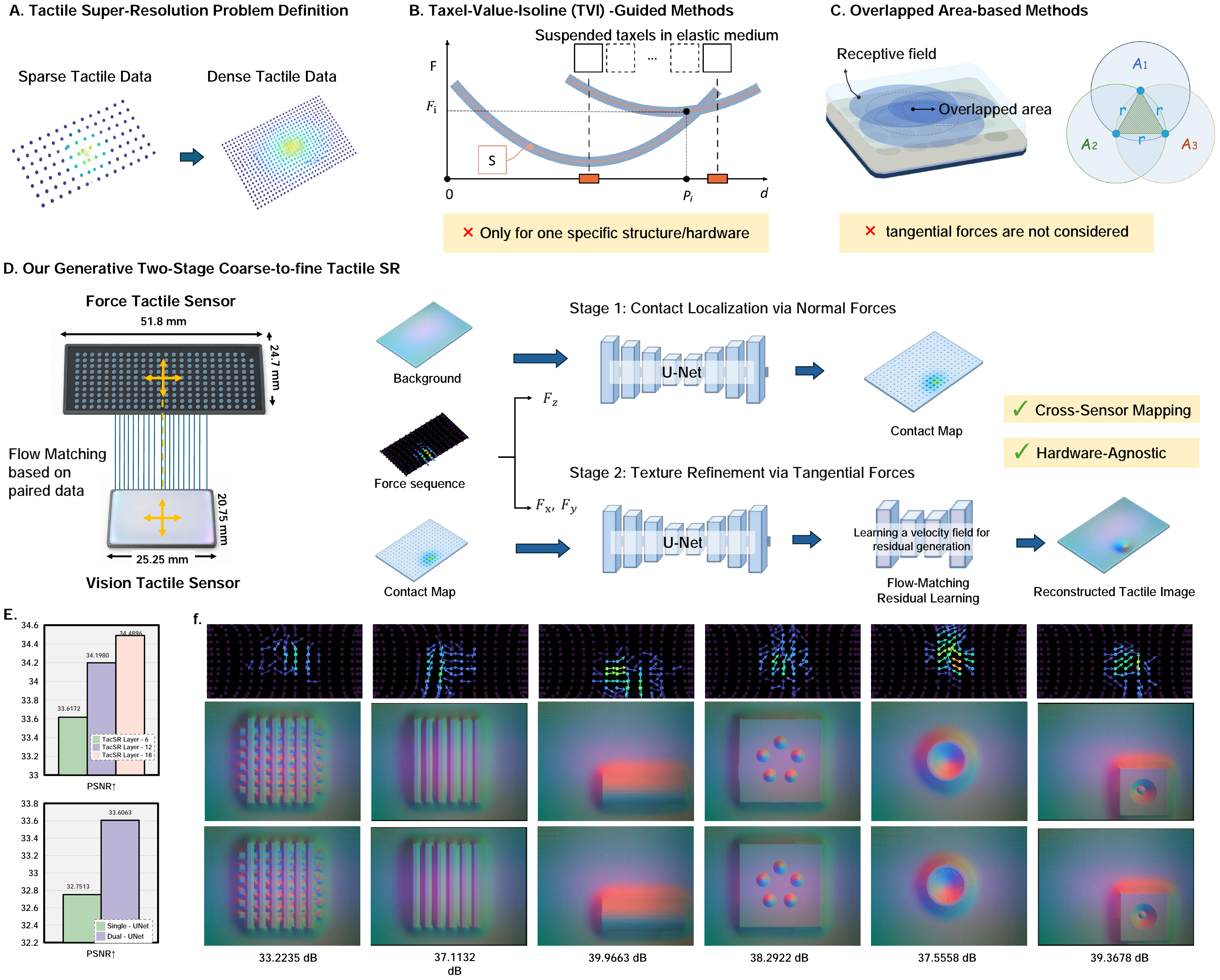}
\caption{\textbf{Super-Resolution for Force Tactile Data in TacDuo.} \textbf{(A)} Problem definitions of tactile super-resolution. \textbf{(B)} Previous taxel-value-isoline (TVI) based methods~\citep{sun2022_34,sun2025_35}, which are only for one specific hardware. \textbf{(C)} Previous overlapped area-based self-attention methods~\citep{kong2025_36}, but they did not consider tangential forces. \textbf{(D)} Our generative two-stage coarse-to-fine tactile SR, which combines three-axis force measurements from 239 taxels with taxel coordinates to generate 240 \ensuremath{\times} 320 tactile images, achieving an approximately \(320 \times\) increase in spatial sampling density. \textbf{(E)} Quantitative results of the network layers and dual U-Net design. \textbf{(F)} Qualitative comparison of generated and ground-truth tactile images across representative contact geometries, alongside the corresponding input force visualizations.}\label{fig:4}
\end{figure}

Fabricating multimodal sensors that integrate multiple tactile sensing principles inevitably increases their size and cost, posing challenges for practical applications. Computational tactile super-resolution provides a related route to overcoming the spatial limitations of sparse sensing, as Fig.~\ref{fig:4}A. Sun and Martius combined taxel value isolines theory with finite-element simulation to guide super-resolution tactile sensor design~\citep{sun2022_34,sun2025_35}. Kong et al. subsequently used deep learning to infer 2,700 virtual taxels from 23 physical taxels~\citep{kong2025_36}. These studies infer contact location or pressure fields; reconstructing optical tactile appearance from force measurements requires learning a correspondence between different sensing representations.

However, these works either rely on the taxel-value-isoline theory from a specific hardware setup or neglect the influence of tangential forces as Fig.~\ref{fig:4}B and Fig.~\ref{fig:4}C. Our approach extends this line of research from estimating dense force or pressure fields to learning a correspondence between force measurements and visual-tactile appearance. To learn this correspondence, we leverage the paired data generated by \textbf{TacDuo} and propose a generative tactile image super-resolution algorithm \textbf{TacSR}, that enables the mapping from sparse taxels to dense pixels as shown in Fig.~\ref{fig:4}D. TacSR utilizes the flow matching algorithm to learn the mapping process and is applicable to arbitrary sparse force-based tactile hardware, e.g. piezoresistive, capacitive, and magnetic sensors, to achieve high-density perceptual capability without changing the hardware. Details of TacSR model is described in the \textbf{Method} session.

\emph{Metrics and Results.} We evaluated \textbf{TacSR} at both quantitative and qualitative methods. Tactile image quality was quantified using peak signal-to-noise ratio (PSNR) to measure pixel-level fidelity and structural consistency, with higher PSNR indicating better reconstruction quality. Figure~4E illustrates that increasing the network layers and dual-U-Net can effectively improve the reconstructed quality in terms of PSNR. Figure~4F visualize the output to validate that our TacSR can generate high-fidelity visual quality compared to the ground-truth vision-based tactile data.

\subsection{Tactile Perception Benchmark}

To validate the effectiveness of \textbf{TacDuo} as a bimodal tactile simulation systems, we construct a 1.51 million-frame dataset and design a six-task comprehensive performance benchmark for evaluation. By evaluating the two modalities separately and jointly, we investigate their respective strengths and how their integration affects perceptual performance.

\emph{Model.} To evaluate the task performance, we propose a tactile representation model in Figure~5A, consisting of a vision-based tactile encoder, a force-based tactile encoder, temporal fusion network and task-oriented heads. They are trained with a multi-task objective that combines cross-entropy losses for classification targets with mean squared error losses for continuous physical targets. The detailed network architectures and optimization procedure are described in the \textbf{Method} section.

\begin{figure}[!htb]
\centering
\includegraphics[width=\linewidth]{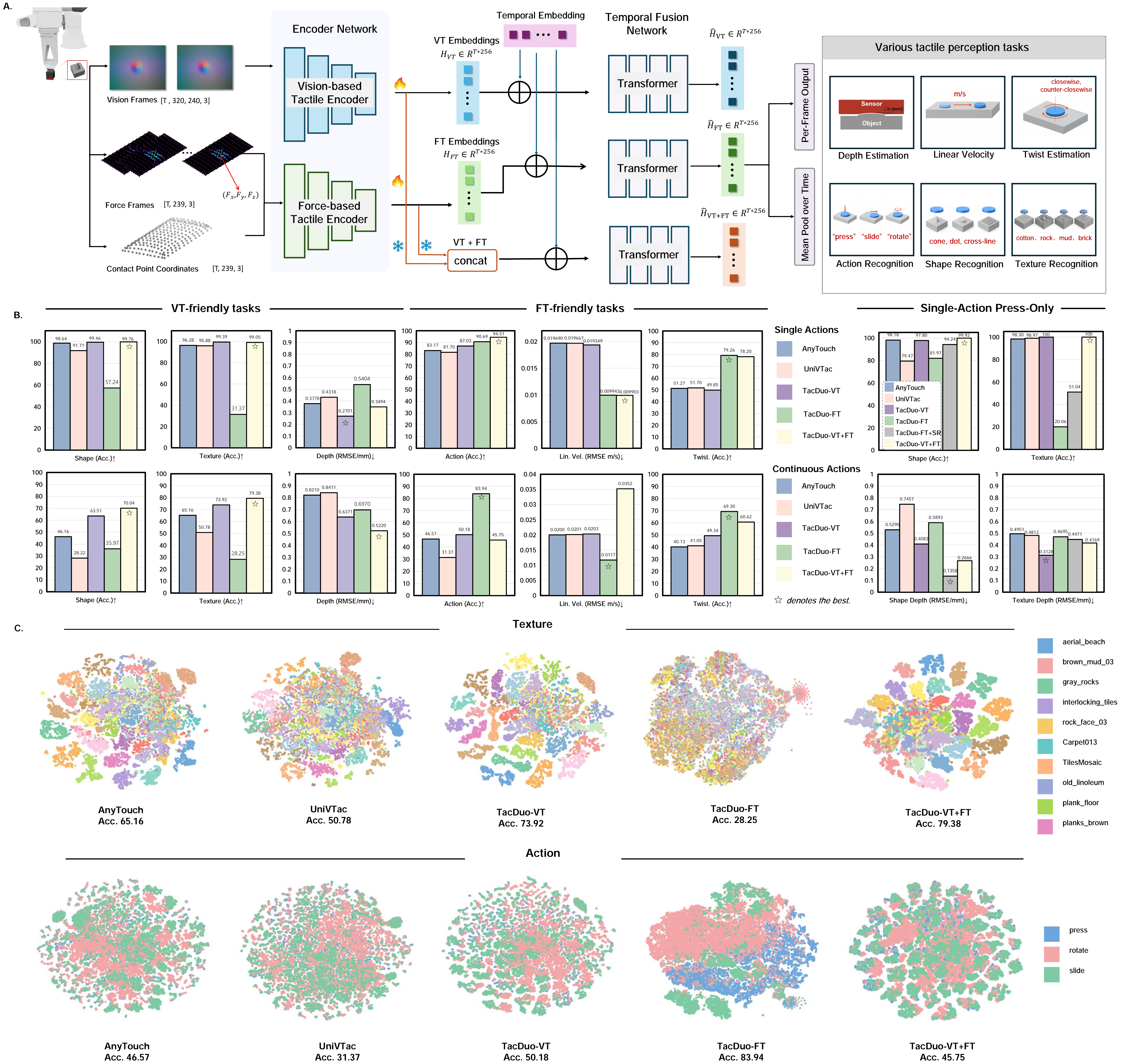}
\caption{\textbf{Performance benchmark of TacDuo bimodal tactile sensing.} \textbf{(A)} Multi-task evaluation framework. TacDuo-VT encodes tactile RGB sequences, whereas TacDuo-FT encodes spatially distributed three-axis force-taxel sequences. Their modality-specific features are passed to task-specific prediction heads or fused to form the bimodal TacDuo model. \textbf{(B)} Performance comparison across six tasks: action, shape, texture, and twist-direction recognition, together with press-depth and linear-velocity estimation. Classification tasks are evaluated using top-1 accuracy, whereas regression tasks are evaluated using RMSE. The results reveal the task-specific strengths of TacDuo-VT and TacDuo-FT and assess the benefit of combining both sensing modalities. \textbf{(C)} T-SNE projections of the encoded tactile features, coloured by ground-truth class. The distributions illustrate the complementary specialization of the two TacDuo sensors, with visual-tactile features favoring geometry and texture discrimination and force-tactile features capturing action-dependent contact dynamics.The fused TacDuo features integrate information from both sensing streams.}\label{fig:5}
\end{figure}

\emph{Tasks and metrics.} We evaluate six tactile-related tasks that span semantic perception and contact dynamics. The semantic tasks comprise action, shape, and texture recognition. The contact-dynamics tasks comprise press-depth estimation, linear-velocity estimation, and twist-direction recognition. Twist direction is formulated as a binary classification task based on the sign of the mean z-axis angular velocity within each temporal window and is evaluated only on rotation samples. Together, these tasks assess whether a representation captures both what is being touched and how the contact evolves over time. We report top-1 accuracy for action, shape, texture, and twist-direction recognition. For regression, we report RMSE in physical units: millimetres for press depth and metres per second for linear velocity. Higher accuracy and lower RMSE indicate better performance.

\emph{Evaluation methods.} We compare five representative tactile representation models. AnyTouch~\citep{feng2025_37} and UniVTac~\citep{chen2026_38} are the latest visual-tactile baselines. The TacDuo-VT take tactile RGB sequences as input using a visual encoder and a temporal Transformer, whereas the TacDuo-FT encodes dense force-taxel sequences together with their spatial coordinates. The TacDuo-VT+FT integrates the encoded visual-tactile and force-tactile features before temporal modeling to jointly predict all semantic and physical targets. Together, these models cover visual-tactile, force-tactile, and dual-modality tactile representations. This comparison examines how visual-tactile, force-tactile, and fused representations support the same prediction tasks.

We evaluate these representations in two interaction settings. Isolated press, slide, and rotate sequences provide structured contact conditions for identifying task-specific performance differences. Continuous sequences combine evolving contact modes to examine how these differences extend beyond isolated actions.

\emph{Results.} Figure~5B demonstrates the complementary task-specific advantages of the two simulators in \textbf{TacDuo}.

Under the single-action evaluation, TacDuo-VT achieves the highest texture accuracy of 99.39\% and the lowest depth RMSE of 0.2701~mm, while attaining 99.46\% shape accuracy. TacDuo-FT performs best in twist-direction recognition (79.26\%) and substantially reduces the linear-velocity RMSE to 0.009943~m/s. By combining both modalities, TacDuo-VT+FT achieves the highest shape and action accuracies of 99.76\% and 94.51\%, respectively, as well as the lowest linear-velocity RMSE of 0.009903~m/s.

To evaluate more realistic and complex contact interactions, We further evaluate the models trained on isolated-action sequences on the continuous-interaction dataset, examining how their task performance extends to evolving contact conditions. TacDuo-VT+FT achieves the highest shape and texture accuracies of 70.04\% and 79.38\%, together with the lowest depth RMSE of 0.5220~mm. In contrast, TacDuo-FT performs best in action recognition (83.94\%), linear-velocity estimation (0.0117~m/s), and twist-direction recognition (69.30\%). Both settings reveal a consistent modality specialization: VT better captures geometry and surface appearance, FT better represents contact dynamics, and VT+FT provides stronger overall performance across semantic and physical tasks.

Besides, on press subset, compared with TacDuo-FT, \textbf{TacSR} increased the mean shape classification accuracy from 81.78\% to 94.24\% and the mean texture classification accuracy from 20.06\% to 51.04\%. The aggregate depth RMSE for shape and texture subset was reduced from 0.5893 mm to 0.1358~mm, and from 0.4695 mm to 0.4471 mm, respectively.

Under the evaluated configurations, these complementary results highlight the principal advantage of \textbf{TacDuo}. Within a unified simulation framework, \textbf{TacDuo} provides both appearance-rich visual-tactile observations and spatially resolved force-tactile measurements. The two sensors do not need to dominate the same tasks to demonstrate this advantage. Instead, their distinct strengths enable \textbf{TacDuo} to support a broader range of semantic and physical-contact tasks than either sensing modality alone. The benchmark further shows that the benefits of combining these complementary observations depend on both the task and the interaction setting, with different patterns of improvement under isolated actions and continuous interactions.

The t-SNE projections in Fig.~\ref{fig:5}C provide qualitative support for this task specialization. TacDuo-VT forms more distinct texture clusters, consistent with its stronger sensitivity to contact geometry and surface appearance. In contrast, TacDuo-FT more clearly separates action classes, reflecting the sensitivity of force trajectories to different contact motions. The fused \textbf{TacDuo} features incorporate information from both sensing streams and preserve class-discriminative structure across the evaluated recognition tasks. Although t-SNE is qualitative and does not measure predictive performance directly, its clustering patterns are consistent with the quantitative results in Fig.~\ref{fig:5}B. Together, these results show that the different simulators capture complementary tactile information and jointly support more comprehensive tactile sensing.

\section{Discussion}

Most recent tactile simulation efforts, such as Taxim~\citep{si2022_15}, FOTS~\citep{zhao2024_16} and TacEX~\citep{nguyen2024_18}, remain predominantly focused on vision-based tactile rendering. However, the relatively low sampling rate (\(30\)Hz) of such approaches significantly limits their capacity to capture the dynamic properties (over \(100\)Hz) of tactile perception.\textbf{TacDuo} bridges the slow- and fast- adaptability of human tactile mechanoreceptors with the capabilities of existing tactile hardware, offering a tactile data synthesis tool that achieves high fidelity, computational efficiency, and scalability for large-scale training. At its core, \textbf{TacDuo} introduces a force-based tactile simulation method that supports large-scale synthesis for a wide range of low-cost sensors, including piezoresistive, capacitive, and electromagnetic types, that rely on force as an intermediate representation, while maintaining strong alignment with real-world measurements. A detailed comparison of tactile simulators is provided in the Supplementary Materials.

\textbf{TacDuo} provides a principled and scalable testbed for developing human-like tactile perception systems, offering a platform for future investigations into how fast-adaptive and slow-adaptive sensing strategies can be coordinated to support robotic tasks such as dexterous manipulation, contact state estimation, and material recognition under diverse physical interaction conditions. Building upon our proposed simulator, we provide a dataset that, compared to existing tools, features a broader range of controlled physical interactions and paired multimodal tactile signals. These paired signals enable different tactile representations to be evaluated against common task labels within the same interaction context. A detailed dataset comparison is provided in the Supplementary Materials.

Building upon our dual-modality simulation system \textbf{TacDuo}, we further propose a learning-based tactile super-resolution neural network \textbf{TacSR} based on large-scale paired dataset. It can enhance low-cost, durable sparse tactile sensors with high-fidelity perceptual resolution. Our approach demonstrates that high-resolution tactile sensing can be achieved without relying on dense and expensive hardware, but rather through efficient computation and post-processing, effectively circumventing the physical and cost constraints of conventional sensor design. This simulation platform provides large-scale data generation for the emerging field of \textbf{computational tactile}. Although the current implementation is validated only on specific sensor modalities, the proposed framework is in principle sensor-agnostic and can be extended to a wide range of low-cost force-based tactile sensors, including piezoresistive, capacitive, and barometric pressure sensors---with minimal architectural adaptation.

Our results offer key insight into the complementary nature of tactile sensing modalities. Under the evaluated configurations, vision-based tactile signals dominate in appearance-centric tasks, such as shape, texture, and depth, while force-based tactile signals excel in dynamics-centric tasks, such as action type, twist, and velocity. These task-specific advantages suggest selecting tactile representations according to the contact properties required by the perceptual objective. The task-dependent benefits of multimodal fusion further highlight the importance of how complementary observations are integrated.Conceptually, this finding is consistent with the distributed organization of biological touch, in which mechanoreceptive afferents with different adaptation properties, receptive fields, and mechanical sensitivities collectively encode tactile interactions (29--31). By drawing on this principle of complementary sensory encoding, \textbf{TacDuo} provides a unified framework for investigating how distinct tactile representations jointly contribute to comprehensive contact perception.

The current implementation is validated only on specific sensor modalities. Extending the framework to additional force-based sensors and coordinating fast- and slow-adapting sensing strategies in robotic manipulation remain directions for future work.

\section{Methods}

We introduce \textbf{TacDuo} with two core components: (i) \textbf{force-based tactile simulator (FTS)}, that acquise the normal and shear force at contacting points and then maps them to given coordinates of taxels at real sensors; (ii) \textbf{vision-based tactile simulator (VTS)}, that uses a virtual camera to capture height map and integrates optical simulation and marker displacement together. To facilitate understanding of the proposed simulation methodology, the finger-shaped GelSight Mini~\citep{gelsightn.d._39} and Paxini tactile sensor~\citep{paxinin.d._40} are used as the simulated target. Fig.~\ref{fig:S1}A illustrates the simulation pipeline. The process begins with the initialization with the configuration of the contacting object, the datasheet of targeted sensor and the simulation engine. A physics-based method is then applied to compute the force and deformation during the contact. Finally, force-tactile and vision-tactile output are generated.

\subsection{Dual-Simulator Design}

\subsubsection{\textbf{Force-based Tactile Simulator}}

To obtain tactile observations from physics engines, we must bridge the mismatch between sparse, irregular contact records and the structured array of tactile signals. Representing the contacts by a resultant force would discard their spatial distribution. We therefore develop a force-tactile sensor model that resolves contact forces with PhysX and distributes each contact over neighboring taxels using an analytical, load-dependent model. This formulation provides spatially resolved, interpretable three-axis taxel responses and supports efficient generation of large-scale synchronized force-tactile data.

The simulator operates in three stages, as shown in Fig.~\ref{fig:S1}B: \textbf{Contact-Point Force Acquisition} (Stage 1), \textbf{Point-to-Taxel Force Projection} (Stage 2), and \textbf{Temporal Filtering and Noise Injection} (Stage 3). The detailed formulation is provided in Supplementary Materials.

\emph{Contact-Point Force Acquisition.} We first acquire the contact information generated by the physics engine. At each simulation step, PhysX detects contact points and determines their world-frame positions, contact normals, and signed separations, from which penetration depths are obtained. Together with the rigid-body states, mass and inertia, and material parameters, these geometric quantities define the contact constraints. PhysX iteratively resolves the normal and frictional constraints using its Temporal Gauss--Seidel (TGS) solver~\citep{corporation2024_41}. The resulting contact impulses are converted into time-averaged forces over the simulation step. Each contact position and its total world-frame force, obtained by adding the normal and tangential force components, are then supplied to the mapper.

\emph{Point-to-Taxel Force Projection.} We import the tactile sensor model into Isaac Sim and attach a local reference frame to each taxel on its sensing surface. The position and total force of each contact are transformed into these local frames to determine the tangential offsets and local force components.

For the \textbf{contact point-to-taxel normal force}, we use a Hertzian-inspired analytical model~\citep{hertz1882_42,johnson1985_43}. The contact normal-force magnitude determines a nominal spreading radius, which is smoothly capped to bound the spatial support under large loads. Within this support, a compact pressure kernel distributes the locally projected normal loading across neighboring taxels. We use a calibrated exponent of three to obtain a localized response; this exponent and the radius saturation are phenomenological choices rather than classical Hertzian predictions. Multiplying the pressure by the taxel area gives the normal force contribution.

For the \textbf{contact point-to-taxel tangential force}, we distribute the local tangential loading in proportion to the normal pressure and impose a local Coulomb friction bound. This instantaneous approximation is motivated by brush formulations and frictional contact mechanics~\citep{mindlin1949_44,mindlin1953_45,deur2004_46}, but does not track bristle deformation or loading history. Multiplying the bounded tangential stresses by the taxel area gives the two shear-force contributions. The total three-axis force at taxel \(i\) and step \(t\) is

\begin{equation}\label{eq:1}
\adjustbox{max width=.91\linewidth}{$\displaystyle \mathbf{F}_{i,t} = \sum_{k = 1}^{K_{t}}\begin{bmatrix}
F_{x,k,i,t}^{w \rightarrow i} \\
F_{y,k,i,t}^{w \rightarrow i} \\
F_{z,k,i,t}^{w \rightarrow i}
\end{bmatrix},$}
\end{equation}

where \(K_{t}\) is the number of contacts and each summand is the contribution from contact \(k\), expressed along the local axes of taxel \(i\). This analytical mapping produces normal and shear force distributions without requiring a full elastomer finite-element solve at each simulation step.

\emph{Temporal Filtering and Noise Injection.} Real tactile sensors exhibit temporal smoothing and hardware-dependent noise. We apply an exponential temporal filter to the taxel forces, with a smoothing coefficient controlling the balance between the current force and the previous filtered response. We then inject noise calibrated using real force-tactile recordings from the ObjTac dataset~\citep{cheng2026_10}:

\begin{equation}\label{eq:2}
\adjustbox{max width=.91\linewidth}{$\displaystyle {\widetilde{\mathbf{F}}}_{i,t} = {\bar{\mathbf{F}}}_{i,t} + \mathbf{m}_{i,t} \odot \mathbf{\eta}_{i,t},\quad\quad\mathbf{\eta}_{i,t} \sim {\widehat{\mathcal{D}}}_{real},$}
\end{equation}

where \({\bar{\mathbf{F}}}_{i,t}\) is the filtered force, \({\widehat{\mathcal{D}}}_{real}\) is the noise model calibrated from real recordings, \(\mathbf{m}_{i,t}\) restricts noise injection to active taxels, and \(\odot\) denotes element-wise multiplication. The resulting signals combine spatially resolved contact loading, temporal smoothing, and noise calibrated from real measurements for scalable force-tactile simulation.

\subsubsection{\textbf{Vision-based Tactile Simulator}}

For vision-based tactile sensing, we target a GelSight Mini sensor based on a modular tactile simulator in TacEx~\citep{nguyen2024_18}. This simulator consists of two components as shown in Fig.~\ref{fig:S1}B, namely \textbf{optical simulation} and \textbf{marker displacement}. Optical simulation follows a height-map rendering pipeline. At each simulation step, a virtual camera captures the object height map near the gel surface. The indentation map is then derived from the height map and gel thickness, smoothed via pyramid Gaussian kernels, and converted into surface normals. These normals are subsequently rendered into an RGB image using a calibrated polynomial look-up table as Taxim~\citep{si2022_15}. Marker simulations utilize the marker distribution functions to compute marker displacement as FOTS~\citep{zhao2024_16}.

\subsection{Dual-Stream Synchronized Tactile Dataset}

Physical interactions in the real world are inherently difficult to reproduce with consistency. Leveraging our proposed \textbf{TacDuo} simulator, we construct a synchronized dual-stream tactile dataset to facilitate more robust evaluation of the effectiveness of tactile sensing in perceptual tasks, under both controlled single-action interactions and temporally varying continuous interactions. This section comprises three key parts, namely: \textbf{Object Asset Construction}, \textbf{Cross-Modality Data Synchronization}, \textbf{Dataset Collection with Diverse Actions}.

\emph{Object asset construction.} The dataset contains 71 object assets, divided into geometry and surface-property subsets. The geometry set consists of 46 objects, comprising 20 common STL shapes adopted from prior GelSight image-generation work~\citep{gomes2021_47}, plus 26 custom Braille-like patterns covering the Latin alphabet. The texture set includes 25 standardized blocks created in-house from public 3D models. All assets were imported into Isaac Sim, converted to USD, and equipped with SDF collision volumes for stable simulation. Each textured surface is paired with a material profile, yielding 25 texture--material pairs with static friction ranging 0.50--1.40, dynamic friction 0.40--1.20, and restitution 0.00--0.30. Metadata further includes density, stiffness, damping, and semantic visual--tactile labels. This design supports controlled comparisons across geometry and surface texture.

\emph{Cross-modality data synchronization.} Unlike force or torque sensors that provide continuous high-frequency signals, vision-based tactile sensors rely on embedded cameras to capture elastomer deformation, and their achievable frame rates are inherently limited by the underlying imaging hardware. A survey of camera-based tactile systems indicates that typical operating rates fall within the tens-of-Hz range \citep{visuotactilecom2026_48}. Photometric sensors such as GelSight and marker-based designs including TacTip and DIGIT/TacTip all operate at roughly video-rate frequencies (~30 Hz)~\citep{lepora2022_49}. Accordingly, we record GelSight-style tactile images at 33.3 Hz (\textbf{every} \(30\) \textbf{ms}) to match these representative hardware rates. Force readings are concurrently sampled at 200 Hz (\textbf{every} \(5\) \textbf{ms}) to retain high-frequency normal and tangential force components. These sampling choices jointly enable \textbf{millisecond-level synchronization} across vision-based and force-based tactile data streams, faithfully reflecting real-sensor characteristics while striking a practical balance between temporal resolution and data throughput.

\emph{Dataset collection with diverse actions.} To enable realistic and complex physical interactions, we adopt two action-recording paradigms:

\textbf{Controlled single-action sequences}: They provide clean and well-defined supervisory signals. Specifically, we use three single actions: \emph{press}, \emph{slide}, and \emph{rotate} to cover complementary tactile dynamics. \emph{Press} captures normal indentation and force buildup; \emph{slide} captures tangential shear and frictional changes; \emph{rotate} captures torsional contact patterns around the surface normal. For each action, the sensor approaches a predefined location and executes a controlled trajectory: press increases indentation depth; slide moves laterally under constant normal load; rotate spins about the contact normal. Data are collected across multiple contact locations per object to enhance spatial coverage and mitigate local bias.

\textbf{Continuous multi-action sequences}: Multiple contact states are concatenated into a single continuous trajectory. This design facilitates evaluation of whether the learned tactile representations can generalize to more realistic dynamic contacts, and serves as a cross-dataset performance evaluation. They introduce interleaved transitions among normal, torsional, and tangential contact regimes while jointly varying contact location and state. This compositional structure yields a more challenging cross-dataset validation relative to single-action data. Each frame is annotated with its active interaction type, facilitating simultaneous evaluation of object-level tactile understanding and action-conditioned dynamic perception.

Prior datasets, including VisGel \citep{li2019_50}, TacQuad \citep{feng2025_37}, Touch100k \citep{cheng2025_51}, Touch and Go \citep{yang2022_52}, FeelAnyForce \citep{shahidzadeh2025_53}, have largely focused on press-only actions, while a few recent efforts (ToucHD-Real \citep{feng2026_54}, TacBench \citep{higuera2025_55}) have explored multi-action settings. To our knowledge, none has addressed complex continuous multi-action collection due to the difficulty of real-world acquisition. A detailed comparison is provided in the Supplementary Materials.

Overall, the dataset contains approximately \(1.51\)\textbf{M synchronized frames} (approximately 332 GB) spanning \textbf{20 geometric shapes}, \textbf{25 texture/material surfaces}, and \textbf{26 Braille patterns}. It combines \textbf{1.25M force-based tactile frames} with \textbf{0.25M vision-based tactile frames} collected under three interaction modes, namely pressing, rotating, and sliding (Fig.~\ref{fig:S1}C). Each sample is accompanied by synchronized semantic, contact, kinematic, pose, and simulation-state annotations.

For each sample, we store the object identity, interaction type, contact location index, indentation depth, end-effector pose, velocity, and simulation timestamp. For the visual-tactile modality, we save the rendered GelSight RGB image. For the force-tactile modality, we save dense taxel-wise force readings, including normal and tangential responses, together with contact points, contact normals, separation distances, sensor pose, and motion states.

\subsection{Super-Resolution Model for Force Tactile Sensor}

Existing natural-image super-resolution methods, such as Chain-of-Zoom~\citep{kim2025_56} and OmniScaleSR~\citep{chai2026_57}, typically support \textbf{upscaling factors of} \(2 \times\) \textbf{to} \(8 \times\)\textbf{, up to} \(32 \times\) \textbf{at extreme cases}. Yet our vision-based and force-tactile sampling rates differ by \textbf{two orders of magnitude}~\citep{kong2025_36}, requiring an ultra-high magnification factor beyond conventional designs. We therefore propose a dedicated super-resolution network for force-tactile upsampling with two key innovations: \textbf{(1) a coarse-to-fine generation strategy with two U-Nets}, where normal force first predicts a coarse deformation mask and tangential force refines it into the full tactile image; and \textbf{(2) a residual prediction mechanism}, that learns only displacement-induced changes, reducing the learning burden and improving the training stability.

This section consists of four parts as shown in Fig.~\ref{fig:4}A, namely, \textbf{Network Design}, \textbf{Coarse-to-fine Generation}, \textbf{Residual Prediction} and \textbf{Training and Inference}.

\emph{Network design.} The model takes the background tactile image, taxel coordinates, and force measurements as inputs. The sensor contains 239 taxels in total, each associated with a two-dimensional coordinate and three force components along the x, y, and z axes. The force measurements are separated into normal and tangential components. The coordinates and force measurements are encoded by the coordinate and force embedding networks to generate context tokens for the coarse prediction and fine generation branches. The coarse prediction branch encodes taxel coordinates and normal forces, while the fine generation branch incorporates taxel coordinates, normal forces, and tangential forces to capture more detailed tactile information. Each embedding is obtained by combining the corresponding linear projections and applying the SiLU activation function. The resulting context tokens are fed into two U-Nets through multi-scale cross-attention, where image features serve as queries and context tokens provide keys and values.

\emph{Coarse-to-fine generation.} The generator adopts a coarse-to-fine architecture consisting of two U-Nets. The first U-Net estimates the coarse contact response using the coarse context tokens, taking the background image concatenated with a zero residual image as a six-channel input to predict a coarse contact-location mask. The second U-Net performs fine-grained tactile generation under the rectified-flow formulation, taking the current residual state, the background image, and the coarse residual as inputs. Conditioned on the time embedding and fine-grained context tokens, it predicts the flow velocity to guide the residual generation process. This two-U-Net architecture provides more effective guidance for tactile reconstruction and achieves higher PSNR than a single-U-Net design with a comparable parameter count.

\emph{Residual prediction.} The model predicts the tactile residual rather than the full tactile image directly. The target residual is obtained by subtracting the background image from the ground-truth tactile image. The final residual is generated by integrating the velocity field predicted by the second U-Net. The reconstructed tactile image is then obtained by adding the predicted residual to the background image and clipping the result to the valid intensity range. This residual prediction strategy reduces the learning burden by focusing on contact-induced changes while avoiding redundant predictions for static background regions.

\emph{Training and inference.} During training, a time step is randomly sampled from a uniform distribution, and an initial Gaussian noise residual is drawn from a standard normal distribution. An intermediate rectified-flow state is then constructed by linearly interpolating between the noise residual and the target residual. The second U-Net predicts the flow velocity, which is used to obtain a one-step estimate of the target residual. The corresponding tactile image is reconstructed by adding the estimated residual to the background image. A contact-location mask loss is applied to supervise the coarse residual mask. Additionally, a feature-level loss is employed to align the encoded representations of the reconstructed and ground-truth tactile images, thereby preserving task-relevant features for downstream prediction. The overall training objective combines the \(\mathcal{L}_{1}\) reconstruction loss, mean squared error loss, contact-location mask loss, and feature-level loss, with weighting coefficients balancing their contributions. Further details are provided in the Supplementary Materials.

During inference, the coarse and fine context tokens, together with the coarse contact-location mask, are computed once from the input force sequence, taxel coordinates, and background image. The residual state is initialized with Gaussian noise and iteratively updated using Euler integration, with the second U-Net predicting the flow velocity at each time step. After the prescribed number of integration steps, the final tactile image is reconstructed by adding the predicted residual to the background image and clipping the result to the valid intensity range. More detailed descriptions of the training and inference procedures are provided in the Supplementary Materials.

\subsection{Tactile Representation Model}

\emph{Network design.} We build a tactile representation model as shown in Figure~5A. For vision-based tactile inputs, we adopt a pretrained ViT-B/16 as a frame-level RGB encoder. The original classification head is removed, and each tactile frame is projected into a 256-dimensional latent space, augmented with temporal positional embeddings, and subsequently processed by a Transformer network across the temporal dimension. For force-tactile inputs, we separately project each taxel's three-axis force vector and 3D spatial coordinates into a shared 256-dimensional embedding space and add the resulting embeddings element-wise. The force encoder first aggregates spatial contact features over the taxel grid, then applies temporal self-attention to model dynamic force evolution along the sequence.

We use a temporal window of \(N_{v} = 2\) consecutive RGB frames for vision-based tactile inputs (sampled every \(30\) ms) and \(N_{f} = 12\) temporally aligned force frames for force-based tactile inputs (sampled every \(5\) ms). This \(1:6\) window ratio mirrors the sampling-rate ratio between the two modalities, ensuring that both streams cover the same physical time span of approximately \(60\) ms. This short window preserves local contact dynamics, including force buildup, sliding-induced shear, and torsional changes from rotation, while avoiding temporal mixing of multiple contact regimes in the continuous-interaction split.

\emph{Training losses.} For both models, classification heads are used for categorical targets, including shape, texture, action and twist, while regression heads are used for continuous physical targets, including press depth and linear velocity. The model is trained using a multi-task objective consisting of four classification losses and two regression losses:

\begin{equation}\label{eq:3}
\adjustbox{max width=.91\linewidth}{$\displaystyle \mathcal{L =}\mathcal{L}_{shape} + \mathcal{L}_{texture} + \mathcal{L}_{depth} + \mathcal{L}_{act} + \mathcal{L}_{lv} + \mathcal{L}_{twist}.$}
\end{equation}

Before computing the regression losses, the depth and linear-velocity targets are standardized using statistics computed from the training set, which is described in Supplementary Materials. Specifically, cross-entropy loss is used for action, shape, texture, and twist-direction recognition, whereas mean squared error (MSE) is used for press-depth and linear-velocity regression. Shape and texture losses are computed only on samples with valid labels; depth loss is evaluated only on finite targets within the valid depth range. The twist-direction loss is applied exclusively to rotation windows, with the direction label derived from the sign of the mean z-axis angular velocity over each temporal window. All regression targets are normalized using training-set statistics prior to loss computation.

\bibliographystyle{assets/plainnat}
\bibliography{paper}

@article{westling1984_1,
  author = {G. Westling and R. S. Johansson},
  title = {{Factors influencing the force control during precision grip}},
  journal = {Exp. Brain Res.},
  volume = {53},
  number = {2},
  pages = {277--284},
  year = {1984},
  doi = {10.1007/bf00238156}
}

@article{luo2017_2,
  author = {S. Luo and J. Bimbo and R. Dahiya and H. Liu},
  title = {{Robotic tactile perception of object properties: A review}},
  journal = {Mechatronics},
  volume = {48},
  pages = {54--67},
  year = {2017},
  doi = {10.1016/j.mechatronics.2017.11.002}
}

@article{suresh2024_3,
  author = {S. Suresh and H. Qi and T. Wu and T. Fan and L. Pineda and M. Lambeta and J. Malik and M. Kalakrishnan and R. Calandra and M. Kaess and J. Ortiz and M. Mukadam},
  title = {{NeuralFeels with neural fields: Visuotactile perception for in-hand manipulation}},
  journal = {Sci. Robot.},
  volume = {9},
  number = {96},
  pages = {eadl0628},
  year = {2024},
  doi = {10.1126/scirobotics.adl0628}
}

@article{yuan2017_4,
  author = {W. Yuan and S. Dong and E. H. Adelson},
  title = {{GelSight: High-resolution robot tactile sensors for estimating geometry and force}},
  journal = {Sensors},
  volume = {17},
  number = {12},
  pages = {2762},
  year = {2017},
  doi = {10.3390/s17122762}
}

@inproceedings{lee2024_5,
  author = {S. Lee and J. Hughes},
  title = {{Morphological and material programability of a hall-effect based soft tactile sensors}},
  booktitle = {2024 IEEE 7th International Conference on Soft Robotics},
  publisher = {IEEE},
  pages = {325--331},
  year = {2024},
  doi = {10.1109/ROBOSOFT60065.2024.10521990}
}

@article{agarwal2025_6,
  author = {A. Agarwal and M. A. Mirzaee and X. Sun and W. Yuan},
  title = {{A modularized design approach for GelSight family of vision-based tactile sensors}},
  journal = {Int. J. Robot. Res.},
  volume = {44},
  number = {13},
  pages = {2195--2214},
  year = {2025},
  doi = {10.1177/02783649251339680}
}

@article{wu2018_7,
  author = {Y. Wu and Y. Liu and Y. Zhou and Q. Man and C. Hu and W. Asghar and F. Li and Z. Yu and J. Shang and G. Liu and M. Liao and R. W. Li},
  title = {{A skin-inspired tactile sensor for smart prosthetics}},
  journal = {Sci. Robot.},
  volume = {3},
  number = {22},
  pages = {eaat0429},
  year = {2018},
  doi = {10.1126/scirobotics.aat0429}
}

@inproceedings{yin2025_8,
  author = {J. Yin and H. Qi and J. Malik and J. Pikul and M. Yim and T. Hellebrekers},
  title = {{Learning in-hand translation using tactile skin with shear and normal force sensing}},
  booktitle = {2025 IEEE International Conference on Robotics and Automation},
  publisher = {IEEE},
  pages = {5850--5856},
  year = {2025},
  doi = {10.1109/ICRA55743.2025.11127974}
}

@article{ye2026_9,
  author = {Q. Ye and Q. Liu and S. Wang and J. Chen and Y. Cui and K. Jin and H. Chen and X. Cai and G. Li and J. Chen},
  title = {{Visual-tactile pretraining and online multitask learning for humanlike manipulation dexterity}},
  journal = {Sci. Robot.},
  volume = {11},
  number = {110},
  pages = {eady2869},
  year = {2026},
  doi = {10.1126/scirobotics.ady2869}
}

@article{cheng2026_10,
  author = {Z. Cheng and Y. Zhang and A. Tang and K. Wang and W. Zhang and H. Li and H. Zhang and L. Song},
  title = {{OmniVTLA: Vision-tactile-language-action models with semantic-aligned tactile sensing}},
  journal = {IEEE Robot. Autom. Lett.},
  volume = {11},
  number = {9},
  pages = {10146--10153},
  year = {2026},
  doi = {10.1109/LRA.2026.3710060}
}

@misc{huang2025_11,
  author = {J. Huang and S. Wang and F. Lin and Y. Hu and C. Wen and Y. Gao},
  title = {{Tactile-VLA: Unlocking vision-language-action model's physical knowledge for tactile generalization}},
  howpublished = {arXiv:2507.09160},
  year = {2025},
  url = {https://arxiv.org/abs/2507.09160},
  eprint = {2507.09160},
  archivePrefix = {arXiv}
}

@article{lampinen2024_12,
  author = {V. Lampinen and A. Koivikko and M. Pihlajam{\"a}ki and V. Sharma and V. Sariola},
  title = {{Soft pneumatic tactile pressure sensor matrix}},
  journal = {Robot. Rep.},
  volume = {2},
  number = {1},
  pages = {rorep.2024.0034},
  year = {2024},
  doi = {10.1089/rorep.2024.0034}
}

@inproceedings{ding2021_13,
  author = {Z. Ding and Y. Y. Tsai and W. W. Lee and B. Huang},
  title = {{Sim-to-real transfer for robotic manipulation with tactile sensory}},
  booktitle = {2021 IEEE/RSJ International Conference on Intelligent Robots and Systems},
  publisher = {IEEE},
  pages = {6778--6785},
  year = {2021},
  doi = {10.1109/IROS51168.2021.9636259}
}

@article{wang2022_14,
  author = {S. Wang and M. Lambeta and P. W. Chou and R. Calandra},
  title = {{TACTO: A fast, flexible, and open-source simulator for high-resolution vision-based tactile sensors}},
  journal = {IEEE Robot. Autom. Lett.},
  volume = {7},
  number = {2},
  pages = {3930--3937},
  year = {2022},
  doi = {10.1109/lra.2022.3146945}
}

@article{si2022_15,
  author = {Z. Si and W. Yuan},
  title = {{Taxim: An example-based simulation model for GelSight tactile sensors}},
  journal = {IEEE Robot. Autom. Lett.},
  volume = {7},
  number = {2},
  pages = {2361--2368},
  year = {2022},
  doi = {10.1109/LRA.2022.3142412}
}

@article{zhao2024_16,
  author = {Y. Zhao and K. Qian and B. Duan and S. Luo},
  title = {{FOTS: A fast optical tactile simulator for Sim2Real learning of tactile-motor robot manipulation skills}},
  journal = {IEEE Robot. Autom. Lett.},
  volume = {9},
  number = {6},
  pages = {5647--5654},
  year = {2024},
  doi = {10.1109/lra.2024.3396665}
}

@article{akinola2025_17,
  author = {I. Akinola and J. Xu and J. Carius and D. Fox and Y. Narang},
  title = {{TacSL: A library for visuotactile sensor simulation and learning}},
  journal = {IEEE Trans. Robot.},
  volume = {41},
  pages = {2645--2661},
  year = {2025},
  doi = {10.1109/tro.2025.3547267}
}

@inproceedings{nguyen2024_18,
  author = {D. H. Nguyen and G. Duret and T. Schneider and A. Kshirsagar and B. Belousov and J. Peters},
  title = {{TacEx: GelSight tactile simulation in Isaac Sim--Combining soft-body and visuotactile simulators}},
  booktitle = {CoRL Workshop on Learning Robot Fine and Dexterous Manipulation: Perception and Control},
  year = {2024},
  url = {https://openreview.net/forum?id=693ZYvzWwD}
}

@misc{su2026_19,
  author = {L. Su and Z. Peng and R. Ren and S. Mao and J. Du and K. Zhang and X. Zhu},
  title = {{TacMap: Bridging the tactile sim-to-real gap via geometry-consistent penetration depth map}},
  howpublished = {arXiv:2602.21625},
  year = {2026},
  url = {https://arxiv.org/abs/2602.21625},
  eprint = {2602.21625},
  archivePrefix = {arXiv}
}

@misc{chung2026_20,
  author = {T. Chung and K. Yamazaki and D. Patel and A. Duburcq and Y. Qiao and K. Fragkiadaki and A. Nayebi},
  title = {{Tactile Genesis: Exploring tactile sensors at scale for learning dexterous tasks}},
  howpublished = {arXiv:2606.22332},
  year = {2026},
  url = {https://arxiv.org/abs/2606.22332},
  eprint = {2606.22332},
  archivePrefix = {arXiv}
}

@article{zhang2026_21,
  author = {X. Zhang and J. Jiang and Z. Chen and Y. Zhao and T. Yang and D. F. Gomes and J. Wang and S. Luo},
  title = {{SimTac: A physics-based simulator for vision-based tactile sensing with biomorphic structures}},
  journal = {Cyborg Bionic Syst.},
  volume = {7},
  pages = {0510},
  year = {2026},
  doi = {10.34133/cbsystems.0510}
}

@article{zhang2025_22,
  author = {C. Zhang and S. Cui and J. Hu and T. Jiang and T. Zhang and R. Wang and S. Wang},
  title = {{TacFlex: Multimode tactile imprints simulation for visuotactile sensors with coating patterns}},
  journal = {IEEE Trans. Robot.},
  volume = {41},
  pages = {3965--3985},
  year = {2025},
  doi = {10.1109/TRO.2025.3576970}
}

@inproceedings{li2025_23,
  author = {Y. Li and W. Du and C. Yu and P. Li and Z. Zhao and T. Liu and C. Jiang and Y. Zhu and S. Huang},
  title = {{Taccel: Scaling up vision-based tactile robotics via high-performance GPU simulation}},
  booktitle = {Advances in Neural Information Processing Systems},
  publisher = {Curran Associates},
  volume = {38},
  pages = {104876--104903},
  year = {2025},
  doi = {10.52202/085713-3162}
}

@inproceedings{si2024_24,
  author = {Z. Si and G. Zhang and Q. Ben and B. Romero and Z. Xian and C. Liu and C. Gan},
  title = {{DiffTactile: A physics-based differentiable tactile simulator for contact-rich robotic manipulation}},
  booktitle = {The Twelfth International Conference on Learning Representations},
  year = {2024},
  url = {https://openreview.net/forum?id=eJHnSg783t}
}

@inproceedings{xu2023_25,
  author = {J. Xu and S. Kim and T. Chen and A. R. Garcia and P. Agrawal and W. Matusik and S. Sueda},
  title = {{Efficient tactile simulation with differentiability for robotic manipulation}},
  booktitle = {Proceedings of the 6th Conference on Robot Learning},
  series = {Proceedings of Machine Learning Research},
  publisher = {PMLR},
  volume = {205},
  pages = {1488--1498},
  year = {2023},
  url = {https://proceedings.mlr.press/v205/xu23b.html}
}

@article{bauza2024_26,
  author = {M. Bauza and A. Bronars and Y. Hou and I. Taylor and N. Chavan-Dafle and A. Rodriguez},
  title = {{SimPLE, a visuotactile method learned in simulation to precisely pick, localize, regrasp, and place objects}},
  journal = {Sci. Robot.},
  volume = {9},
  number = {91},
  pages = {eadi8808},
  year = {2024},
  doi = {10.1126/scirobotics.adi8808}
}

@article{barreiros2025_27,
  author = {J. A. Barreiros and A. {\"O}. {\"O}nol and M. Zhang and S. Creasey and A. Goncalves and A. Beaulieu and A. Bhat and K. M. Tsui and A. Alspach},
  title = {{Learning contact-rich whole-body manipulation with example-guided reinforcement learning}},
  journal = {Sci. Robot.},
  volume = {10},
  number = {105},
  pages = {eads6790},
  year = {2025},
  doi = {10.1126/scirobotics.ads6790}
}

@article{ojaghi2025_28,
  author = {P. Ojaghi and R. Mir and A. Marjaninejad and A. Erwin and M. Wehner and F. J. Valero-Cuevas},
  title = {{Curriculum is more influential than haptic feedback when learning object manipulation}},
  journal = {Sci. Adv.},
  volume = {11},
  number = {14},
  pages = {eadp8407},
  year = {2025},
  doi = {10.1126/sciadv.adp8407}
}

@article{saal2014_29,
  author = {H. P. Saal and S. J. Bensmaia},
  title = {{Touch is a team effort: Interplay of submodalities in cutaneous sensibility}},
  journal = {Trends Neurosci.},
  volume = {37},
  number = {12},
  pages = {689--697},
  year = {2014},
  doi = {10.1016/j.tins.2014.08.012}
}

@article{scheibert2009_30,
  author = {J. Scheibert and S. Leurent and A. Prevost and G. Debr{\'e}geas},
  title = {{The role of fingerprints in the coding of tactile information probed with a biomimetic sensor}},
  journal = {Science},
  volume = {323},
  number = {5920},
  pages = {1503--1506},
  year = {2009},
  doi = {10.1126/science.1166467}
}

@article{connor1992_31,
  author = {C. E. Connor and K. O. Johnson},
  title = {{Neural coding of tactile texture: Comparison of spatial and temporal mechanisms for roughness perception}},
  journal = {J. Neurosci.},
  volume = {12},
  number = {9},
  pages = {3414--3426},
  year = {1992},
  doi = {10.1523/JNEUROSCI.12-09-03414.1992}
}

@inproceedings{han2026_32,
  author = {B. Han and A. Joshi and J. Deng},
  title = {{Zero-shot Sim2Real transfer for magnet-based tactile sensor on insertion tasks}},
  booktitle = {2026 IEEE International Conference on Robotics and Automation},
  publisher = {IEEE},
  pages = {13677--13684},
  year = {2026},
  doi = {10.1109/icra57385.2026.11696106}
}

@inproceedings{dang2026_33,
  author = {An Thanh Dang and Jayjun Lee and Mustafa Mukadam and X. Alice Wu and Bernadette Bucher and Manikantan Nambi and Nima Fazeli},
  title = {{HydroShear: Hydroelastic shear simulation for tactile sim-to-real reinforcement learning}},
  booktitle = {Proceedings of Robotics: Science and Systems XXII},
  address = {Sydney, Australia},
  year = {2026},
  doi = {10.15607/RSS.2026.XXII.155}
}

@article{sun2022_34,
  author = {H. Sun and G. Martius},
  title = {{Guiding the design of superresolution tactile skins with taxel value isolines theory}},
  journal = {Sci. Robot.},
  volume = {7},
  number = {63},
  pages = {eabm0608},
  year = {2022},
  doi = {10.1126/scirobotics.abm0608}
}

@article{sun2025_35,
  author = {H. Sun and A. Spiers and H. Lee and J. Fiene and G. Martius},
  title = {{Sensing multi-directional forces at superresolution using taxel value isoline theory}},
  journal = {Nat. Commun.},
  volume = {16},
  number = {1},
  pages = {8031},
  year = {2025},
  doi = {10.1038/s41467-025-63230-7}
}

@article{kong2025_36,
  author = {D. Kong and Y. Lu and S. Zhou and M. Wang and G. Pang and B. Wang and L. Chen and X. Huang and H. Lyu and K. Xu and G. Yang},
  title = {{Super-resolution tactile sensor arrays with sparse units enabled by deep learning}},
  journal = {Sci. Adv.},
  volume = {11},
  number = {27},
  pages = {eadv2124},
  year = {2025},
  doi = {10.1126/sciadv.adv2124}
}

@inproceedings{feng2025_37,
  author = {R. Feng and J. Hu and W. Xia and T. Gao and A. Shen and Y. Sun and B. Fang and D. Hu},
  title = {{AnyTouch: Learning unified static-dynamic representation across multiple visuo-tactile sensors}},
  booktitle = {The Thirteenth International Conference on Learning Representations},
  year = {2025},
  url = {https://openreview.net/forum?id=XToAemis1h}
}

@inproceedings{chen2026_38,
  author = {B. Chen and W. Wan and T. Chen and C. Xu and X. Guo and Y. Qi and H. Zhang and F. Shi and L. Wu and T. Xu and Y. Wu and R. Li and X. Yang and P. Luo and W. Sui and Y. Mu},
  title = {{UniVTAC: A unified simulation platform for visuo-tactile manipulation data generation, learning, and benchmarking}},
  booktitle = {10th Conference on Robot Learning},
  year = {2026},
  url = {https://openreview.net/forum?id=CtcahYuPBL}
}

@misc{gelsightn.d._39,
  author = {{GelSight}},
  title = {{GelSight mini}},
  howpublished = {\url{https://www.gelsight.com/products/gelsightmini/}},
  year = {2022},
  url = {https://www.gelsight.com/products/gelsightmini/}
}

@misc{paxinin.d._40,
  author = {{Paxini}},
  title = {{PX-6AX GEN2 tactile sensor}},
  howpublished = {\url{https://paxini.com/en/ax/gen2}},
  url = {https://paxini.com/en/ax/gen2},
  note = {n.d.}
}

@misc{corporation2024_41,
  author = {{NVIDIA Corporation}},
  title = {{Rigid body dynamics: Constraint solver and temporal gauss--seidel. PhysX 5.4.1 Documentation}},
  howpublished = {\url{https://nvidia-omniverse.github.io/PhysX/physx/5.4.1/docs/RigidBodyDynamics.html}},
  year = {2024},
  url = {https://nvidia-omniverse.github.io/PhysX/physx/5.4.1/docs/RigidBodyDynamics.html}
}

@article{hertz1882_42,
  author = {H. Hertz},
  title = {{Ueber die Ber{\"u}hrung fester elastischer K{\"o}rper}},
  journal = {J. Reine Angew. Math.},
  volume = {92},
  pages = {156--171},
  year = {1882},
  doi = {10.1515/crll.1882.92.156}
}

@book{johnson1985_43,
  author = {K. L. Johnson},
  title = {{Contact Mechanics}},
  publisher = {Cambridge University Press},
  year = {1985},
  doi = {10.1017/CBO9781139171731}
}

@article{mindlin1949_44,
  author = {R. D. Mindlin},
  title = {{Compliance of elastic bodies in contact}},
  journal = {J. Appl. Mech.},
  volume = {16},
  number = {3},
  pages = {259--268},
  year = {1949},
  doi = {10.1115/1.4009973}
}

@article{mindlin1953_45,
  author = {R. D. Mindlin and H. Deresiewicz},
  title = {{Elastic spheres in contact under varying oblique forces}},
  journal = {J. Appl. Mech.},
  volume = {20},
  pages = {327--344},
  year = {1953},
  doi = {10.1115/1.4010702}
}

@article{deur2004_46,
  author = {J. Deur and J. Asgari and D. Hrovat},
  title = {{A 3D brush-type dynamic tire friction model}},
  journal = {Veh. Syst. Dyn.},
  volume = {42},
  number = {3},
  pages = {133--173},
  year = {2004},
  doi = {10.1080/00423110412331282887}
}

@article{gomes2021_47,
  author = {D. F. Gomes and P. Paoletti and S. Luo},
  title = {{Generation of GelSight tactile images for Sim2Real learning}},
  journal = {IEEE Robot. Autom. Lett.},
  volume = {6},
  number = {2},
  pages = {4177--4184},
  year = {2021},
  doi = {10.1109/LRA.2021.3063925}
}

@misc{visuotactilecom2026_48,
  author = {{Visuotactile.com}},
  title = {{Visuotactile sensing --- a field guide to camera-based tactile sensors}},
  howpublished = {\url{https://visuotactile.com/}},
  year = {2026},
  url = {https://visuotactile.com/}
}

@article{lepora2022_49,
  author = {N. F. Lepora and Y. Lin and B. Money-Coomes and J. Lloyd},
  title = {{DigiTac: A DIGIT-TacTip hybrid tactile sensor for comparing low-cost high-resolution robot touch}},
  journal = {IEEE Robot. Autom. Lett.},
  volume = {7},
  number = {4},
  pages = {9382--9388},
  year = {2022},
  doi = {10.1109/LRA.2022.3190641}
}

@inproceedings{li2019_50,
  author = {Y. Li and J. Y. Zhu and R. Tedrake and A. Torralba},
  title = {{Connecting touch and vision via cross-modal prediction}},
  booktitle = {2019 IEEE/CVF Conference on Computer Vision and Pattern Recognition},
  publisher = {IEEE},
  pages = {10601--10610},
  year = {2019},
  doi = {10.1109/CVPR.2019.01086}
}

@article{cheng2025_51,
  author = {N. Cheng and J. Xu and C. Guan and J. Gao and W. Wang and Y. Li and F. Meng and J. Zhou and B. Fang and W. Han},
  title = {{Touch100k: A large-scale touch-language-vision dataset for touch-centric multimodal representation}},
  journal = {Inf. Fusion},
  volume = {124},
  pages = {103305},
  year = {2025},
  doi = {10.1016/j.inffus.2025.103305}
}

@inproceedings{yang2022_52,
  author = {F. Yang and C. Ma and J. Zhang and J. Zhu and W. Yuan and A. Owens},
  title = {{Touch and go: Learning from human-collected vision and touch}},
  booktitle = {Advances in Neural Information Processing Systems},
  publisher = {Curran Associates},
  volume = {35},
  pages = {8081--8103},
  year = {2022},
  doi = {10.52202/068431-0587}
}

@inproceedings{shahidzadeh2025_53,
  author = {A. H. Shahidzadeh and G. M. Caddeo and K. Alapati and L. Natale and C. Ferm{\"u}ller and Y. Aloimonos},
  title = {{FeelAnyForce: Estimating contact force feedback from tactile sensation for vision-based tactile sensors}},
  booktitle = {2025 IEEE International Conference on Robotics and Automation},
  publisher = {IEEE},
  pages = {251--257},
  year = {2025},
  doi = {10.1109/ICRA55743.2025.11127723}
}

@inproceedings{feng2026_54,
  author = {R. Feng and Y. Zhou and S. Mei and D. Zhou and P. Wang and S. Cui and B. Fang and G. Yao and D. Hu},
  title = {{AnyTouch 2: General optical tactile representation learning for dynamic tactile perception}},
  booktitle = {The Fourteenth International Conference on Learning Representations},
  year = {2026},
  url = {https://openreview.net/forum?id=ndilONnABZ}
}

@inproceedings{higuera2025_55,
  author = {C. Higuera and A. Sharma and C. K. Bodduluri and T. Fan and P. Lancaster and M. Kalakrishnan and M. Kaess and B. Boots and M. Lambeta and T. Wu and M. Mukadam},
  title = {{Sparsh: Self-supervised touch representations for vision-based tactile sensing}},
  booktitle = {Proceedings of the 8th Conference on Robot Learning},
  series = {Proceedings of Machine Learning Research},
  publisher = {PMLR},
  volume = {270},
  pages = {885--915},
  year = {2025},
  url = {https://proceedings.mlr.press/v270/higuera25a.html}
}

@inproceedings{kim2025_56,
  author = {B. S. Kim and J. Kim and J. C. Ye},
  title = {{Chain-of-Zoom: Extreme super-resolution via scale autoregression and preference alignment}},
  booktitle = {Advances in Neural Information Processing Systems},
  publisher = {Curran Associates},
  volume = {38},
  pages = {139044--139076},
  year = {2025},
  doi = {10.52202/085713-4181}
}

@article{chai2026_57,
  author = {X. Chai and Z. Cheng and Y. Zhang and H. Zhang and Y. Qin and Y. Yang and R. Xie and L. Song},
  title = {{OmniScaleSR: Unleashing scale-controlled diffusion prior for faithful and realistic arbitrary-scale image super-resolution}},
  journal = {IEEE Trans. Circuits Syst. Video Technol.},
  volume = {36},
  number = {5},
  pages = {6284--6298},
  year = {2026},
  doi = {10.1109/TCSVT.2025.3642578}
}

@inproceedings{church2022_58,
  author = {A. Church and J. Lloyd and R. Hadsell and N. F. Lepora},
  title = {{Tactile sim-to-real policy transfer via real-to-sim image translation}},
  booktitle = {Proceedings of the 5th Conference on Robot Learning},
  series = {Proceedings of Machine Learning Research},
  publisher = {PMLR},
  volume = {164},
  pages = {1645--1654},
  year = {2022},
  url = {https://proceedings.mlr.press/v164/church22a.html}
}

@article{lin2022_59,
  author = {Y. Lin and J. Lloyd and A. Church and N. F. Lepora},
  title = {{Tactile gym 2.0: Sim-to-real deep reinforcement learning for comparing low-cost high-resolution robot touch}},
  journal = {IEEE Robot. Autom. Lett.},
  volume = {7},
  number = {4},
  pages = {10754--10761},
  year = {2022},
  doi = {10.1109/LRA.2022.3195195}
}

@misc{coumans2016_60,
  author = {E. Coumans and Y. Bai},
  title = {{PyBullet, a Python module for physics simulation for games, robotics and machine learning}},
  howpublished = {\url{https://pybullet.org/}},
  year = {2016},
  url = {https://pybullet.org/},
  note = {Software, 2016--2021}
}

@article{chen2023_61,
  author = {Z. Chen and S. Zhang and S. Luo and F. Sun and B. Fang},
  title = {{Tacchi: A pluggable and low computational cost elastomer deformation simulator for optical tactile sensors}},
  journal = {IEEE Robot. Autom. Lett.},
  volume = {8},
  number = {3},
  pages = {1239--1246},
  year = {2023},
  doi = {10.1109/LRA.2023.3237042}
}

@article{sun2026_62,
  author = {Y. Sun and S. Zhang and W. Li and S. Yang and D. Li and J. Du and D. Guo and J. Zhang and B. Fang},
  title = {{Tacchi 2.0: A low computational cost and comprehensive dynamic contact simulator for vision-based tactile sensors}},
  journal = {Sens. Actuators A Phys.},
  volume = {405},
  pages = {117856},
  year = {2026},
  doi = {10.1016/j.sna.2026.117856}
}

@inproceedings{makoviychuk2021_63,
  author = {V. Makoviychuk and L. Wawrzyniak and Y. Guo and M. Lu and K. Storey and M. Macklin and D. Hoeller and N. Rudin and A. Allshire and A. Handa and G. State},
  title = {{Isaac Gym: High Performance GPU Based Physics Simulation For Robot Learning}},
  booktitle = {Proceedings of the Neural Information Processing Systems Track on Datasets and Benchmarks},
  volume = {1},
  year = {2021},
  url = {https://datasets-benchmarks-proceedings.neurips.cc/paper_files/paper/2021/hash/28dd2c7955ce926456240b2ff0100bde-Abstract-round2.html}
}

@inproceedings{ruppel2018_64,
  author = {P. Ruppel and Y. Jonetzko and M. G{\"o}rner and N. Hendrich and J. Zhang},
  title = {{Simulation of the SynTouch BioTac sensor}},
  booktitle = {Intelligent Autonomous Systems 15},
  publisher = {Springer},
  pages = {374--387},
  year = {2018},
  doi = {10.1007/978-3-030-01370-7_30}
}

@inproceedings{narang2021_65,
  author = {Y. Narang and B. Sundaralingam and M. Macklin and A. Mousavian and D. Fox},
  title = {{Sim-to-real for robotic tactile sensing via physics-based simulation and learned latent projections}},
  booktitle = {2021 IEEE International Conference on Robotics and Automation},
  publisher = {IEEE},
  pages = {6444--6451},
  year = {2021},
  doi = {10.1109/ICRA48506.2021.9561969}
}

@inproceedings{todorov2012_66,
  author = {E. Todorov and T. Erez and Y. Tassa},
  title = {{MuJoCo: A physics engine for model-based control}},
  booktitle = {2012 IEEE/RSJ International Conference on Intelligent Robots and Systems},
  publisher = {IEEE},
  pages = {5026--5033},
  year = {2012},
  doi = {10.1109/IROS.2012.6386109}
}

@misc{leins2025_67,
  author = {D. P. Leins and F. Patzelt and R. Haschke},
  title = {{HydroelasticTouch: Simulation of tactile sensors with hydroelastic contact surfaces}},
  howpublished = {arXiv:2501.08077},
  year = {2025},
  url = {https://arxiv.org/abs/2501.08077},
  eprint = {2501.08077},
  archivePrefix = {arXiv}
}

@inproceedings{fu2024_68,
  author = {L. Fu and G. Datta and H. Huang and W. C. H. Panitch and J. Drake and J. Ortiz and M. Mukadam and M. Lambeta and R. Calandra and K. Goldberg},
  title = {{A touch, vision, and language dataset for multimodal alignment}},
  booktitle = {Proceedings of the 41st International Conference on Machine Learning},
  series = {Proceedings of Machine Learning Research},
  publisher = {PMLR},
  volume = {235},
  pages = {14080--14101},
  year = {2024},
  url = {https://proceedings.mlr.press/v235/fu24b.html}
}

@inproceedings{schneider2026_69,
  author = {T. Schneider and G. Duret and C. de Farias and R. Calandra and L. Chen and J. Peters},
  title = {{Tactile MNIST: Benchmarking active tactile perception}},
  booktitle = {The Fortieth Annual Conference on Neural Information Processing Systems Evaluations and Datasets Track},
  year = {2026},
  url = {https://openreview.net/forum?id=3yMkqerEOt}
}

@inproceedings{luu2026_70,
  author = {Q. K. Luu and P. Zhou and Z. Xu and Z. Zhang and Q. Qiu and Y. She},
  title = {{ManiFeel: Benchmarking and understanding visuotactile manipulation policy learning}},
  booktitle = {CVPR Workshop on Sense of Space: Multi-Sensory Modeling for Embodied Intelligence},
  year = {2026},
  url = {https://openreview.net/forum?id=f6eOLa6gOO}
}

@misc{corporation2024_71,
  author = {{NVIDIA Corporation}},
  title = {{PxContactPairPoint: PhysX SDK API documentation. PhysX 5.4.1 Documentation}},
  howpublished = {\url{https://nvidia-omniverse.github.io/PhysX/physx/5.4.1/_api_build/structPxContactPairPoint.html}},
  year = {2024},
  url = {https://nvidia-omniverse.github.io/PhysX/physx/5.4.1/_api_build/structPxContactPairPoint.html}
}

@article{cong2026_72,
  author = {Q. Cong and S. Oh and W. Fan and S. Luo and K. Althoefer and D. Zhang},
  title = {{TacEva: A performance evaluation framework for vision-based tactile sensors}},
  journal = {Adv. Intell. Syst.},
  volume = {8},
  number = {4},
  pages = {e202501179},
  year = {2026},
  doi = {10.1002/aisy.202501179}
}

@article{sun2026spike,
  author = {Sun, Hao and Gao, Xin and Niu, Wanhao and Li, Longwei and Song, Yutong and Liu, Lei and Zhou, Huaidong and Liu, Huaping and Wang, Zhong Lin and Pu, Xiong and Sun, Fuchun},
  title = {{A spike--language dual framework bridges fast perception and deep reasoning in artificial tactile somatosensory systems}},
  journal = {Nat. Sens.},
  volume = {1},
  number = {9},
  pages = {799--810},
  year = {2026},
  doi = {10.1038/s44460-026-00108-1}
}

\section{Appendix}
\setcounter{figure}{0}\setcounter{table}{0}\setcounter{equation}{0}
\renewcommand{\thefigure}{S\arabic{figure}}
\renewcommand{\thetable}{S\arabic{table}}
\renewcommand{\theequation}{S\arabic{equation}}
\renewcommand{\theHequation}{supp.\arabic{equation}}

\subsection{Related Works}

\subsubsection{Tactile Simulation}

The development of high-fidelity tactile simulators is essential for bridging the gap between simulation and real-world robotic manipulation. Current research in tactile simulation is primarily categorized based on the sensor's physical principles into vision-based tactile simulation and force-based tactile simulation, summarized in Table~\ref{tab:S1}.

\emph{Vision-based Tactile Simulation.} Vision-based tactile sensors, such as the GelSight series, capture dense spatial topography by translating elastomer deformation into photometric signals. Accurate simulation of such sensors requires a coupled treatment of contact mechanics and optical imaging. Early simulators like Tacto \citep{wang2022_14} and environments in Tactile-Gym \citep{church2022_58,lin2022_59} approximate contact geometry using rigid-body penetration depths from PyBullet \citep{coumans2016_60}, treating penetration as an efficient proxy for local deformation. To explicitly model elastomer mechanics, Tacchi \citep{chen2023_61,sun2026_62} employs the Material Point Method (MLS-MPM) to compute localized elastomer deformation, generating a surface depth field that is then projected into tactile images through an explicit optical rendering model consistent with camera and illumination geometry.

DiffTactile \citep{si2024_24} combines FEM-based elastomer mechanics, MLS-MPM object models, and penalty-based contact with a pixel-wise neural model of the sensor's optical response. In addition to contact forces and marker displacements, it synthesizes tactile images, while its differentiable formulation enables gradient-based system identification and manipulation optimization.

To improve rendering efficiency, Taxim \citep{si2022_15} introduces a calibrated polynomial look-up table (LUT) that maps deformed geometries directly to pixel intensities based on a small set of real sensor samples, bypassing explicit light transport calculations and approximating the photometric response of the embedded camera and lighting system.

FOTS \citep{zhao2024_16} provides an efficient optical tactile simulation framework that combines tactile image synthesis with marker-motion modeling to reproduce sensor responses under contact.

Building on Taxim and FOTS, TacEx \citep{nguyen2024_18} integrates a soft-body contact solver (GIPC) within Isaac Sim, captures geometric deformation via virtual depth cameras, and leverages Taxim's LUT pipeline to rapidly synthesize plausible visual-tactile images. TacSL \citep{akinola2025_17} provides a GPU-accelerated framework for simultaneous visual-tactile rendering.

TacFlex \citep{zhang2025_22} links FEM-computed elastomer deformation to tactile images with arbitrary coating patterns, marker motion, and 3D point clouds, using ray-tracing-based rectification to account for multi-medium refraction. More recently, SimTac \citep{zhang2026_21} combines particle-based deformation modeling, light-field rendering, and learned mechanical-response prediction to support biomorphic sensor geometries and diverse materials.

\begin{table}[!htb]
\centering\caption{Comparison of recent tactile simulators. Here, we primarily focus on common tactile outputs, omitting auxiliary channels such as audio or temperature. \textbf{Deform.} denotes deformation-related outputs, including displacement fields, marker motion, and deformation/depth maps. \textbf{Force} denotes the force field at the contacting areas or points. \textbf{Pos.} denotes the contact position. \textbf{Taxel-F} denotes the grid-based taxel force, corresponding to the configuration of tactile sensors.}\label{tab:S1}
\setlength{\tabcolsep}{1.7pt}\renewcommand{\arraystretch}{1.14}
\scriptsize
\begin{adjustbox}{max totalsize={\linewidth}{.82\textheight}}
\begin{tabular}{>{\raggedright\arraybackslash}p{0.1779\linewidth}>{\centering\arraybackslash}p{0.1062\linewidth}>{\centering\arraybackslash}p{0.1230\linewidth}>{\centering\arraybackslash}p{0.0661\linewidth}>{\centering\arraybackslash}p{0.0914\linewidth}>{\centering\arraybackslash}p{0.0724\linewidth}>{\centering\arraybackslash}p{0.0618\linewidth}>{\centering\arraybackslash}p{0.0851\linewidth}>{\centering\arraybackslash}p{0.1357\linewidth}}
\toprule
\textbf{Simulator} & \textbf{Venue} & \textbf{Backend} & \multicolumn{5}{c}{\textbf{Tactile type}} & \textbf{Tactile shape} \\
 &  &  & \textbf{RGB} & \textbf{Deform.} & \textbf{Force} & \textbf{Pos.} & \textbf{Taxel-F} & \textbf{(RGB/Taxel)} \\
\midrule
\multicolumn{9}{c}{\emph{Vision-based tactile simulator}} \\
TACTO~\citep{wang2022_14} & ICRA 2022 & PyBullet & \(\checkmark\) & \(\times\) & \(\times\) & \(\times\) & \(\times\) & \(160 \times 120\) \\
Taxim~\citep{si2022_15} & RA-L 2022 & PyBullet & \(\checkmark\) & \(\checkmark\) & \(\times\) & \(\times\) & \(\times\) & \(640 \times 480\) \\
FOTS~\citep{zhao2024_16} & RA-L 2024 & MuJoCo & \(\checkmark\) & \(\checkmark\) & \(\times\) & \(\times\) & \(\times\) & \(320 \times 240\) \\
TacSL~\citep{akinola2025_17} & T-RO 2025 & NV. Isaac & \(\checkmark\) & \(\times\) & \(\checkmark\) & \(\times\) & \(\checkmark\) & \(320 \times 240/14 \times 10\) \\
TacEX~\citep{nguyen2024_18} & CoRL 2024 & NV. Isaac & \(\checkmark\) & \(\checkmark\) & \(\times\) & \(\times\) & \(\times\) & \(320 \times 240\) \\
SimPLE~\citep{bauza2024_26} & Science Robotics 2024 & Depth rendering & \(\times\) & \(\checkmark\) & \(\times\) & \(\times\) & \(\times\) & Not specified \\
SimTac~\citep{zhang2026_21} & Cyborg and Bionic Systems 2026 & Custom simulator & \(\checkmark\) & \(\checkmark\) & \(\checkmark\) & \(\times\) & \(\times\) & \(1280 \times 960\) \\
TacFlex~\citep{zhang2025_22} & T-RO 2025 & NV. Isaac & \(\checkmark\) & \(\checkmark\) & \(\times\) & \(\checkmark\) & \(\times\) & \(H \times W^{\dagger}\) \\
DiffTactile~\citep{si2024_24} & ICLR 2024 & Tacchi & \(\checkmark\) & \(\checkmark\) & \(\checkmark\) & \(\checkmark\) & \(\times\) & \(640 \times 480\) \\
\multicolumn{9}{c}{\emph{Force-based tactile simulator}} \\
TacMap~\citep{su2026_19} & arXiv 2026 & NV. Isaac & \(\times\) & \(\checkmark\) & \(\checkmark\) & \(\checkmark\) & \(\times\) & \(H \times W^{\dagger}\) \\
HydroShear~\citep{dang2026_33} & RSS 2026 & NV. Isaac & \(\times\) & \(\checkmark\) & \(\checkmark\) & \(\checkmark\) & \(\checkmark\) & \(9 \times 7\) \\
\multicolumn{9}{c}{\emph{Multi-modality simulator}} \\
Tactile Genesis~\citep{chung2026_20} & arXiv 2026 & Genesis World & \(\times\) & \(\checkmark\) & \(\checkmark\) & \(\checkmark\) & \(\checkmark\) & \(N \times P \ast\) \\
\textbf{TacDuo} & \textbf{This work} & \textbf{NV. Isaac Sim} & \(\mathbf{\checkmark}\) & \(\mathbf{\checkmark}\) & \(\mathbf{\checkmark}\) & \(\mathbf{\checkmark}\) & \(\mathbf{\checkmark}\) & \textbf{320}\(\mathbf{\times}\)\textbf{240 /239} \\
\bottomrule
\end{tabular}
\end{adjustbox}
\par\smallskip\raggedright \textbf{Notes.} \(^{\dagger}\): \(H\) and \(W\) denote the spatial dimensions of the tactile image or deformation/depth map. \(\ast\): \(N\) denotes the number of taxels, and \(P\) denotes the number of attributes per taxel; these dimensions depend on the sensor configuration. \(\checkmark\)~denotes an explicitly reported output, whereas \(\times\)~denotes an output not explicitly reported, rather than necessarily unsupported.
\end{table}

\emph{Force-based Tactile Simulation.} Force-tactile simulation aims to convert contact mechanics into tactile measurements such as taxel-wise normal/shear forces, pressure maps, or aggregate wrench signals. A common and scalable paradigm relies on constraint-based rigid-body engines, such as PhysX in Isaac Gym \citep{makoviychuk2021_63}, where contact and friction constraints are resolved iteratively to generate contact impulses. Beyond rigid-body contact, prior work has introduced physics-based models to better approximate compliant tactile responses. Early BioTac simulation \citep{ruppel2018_64} explored contact-to-signal modeling for the SynTouch BioTac sensor, while Narang et al. \citep{narang2021_65} further model the BioTac with FEM and learn latent projections from simulated deformation fields to real electrical signals. Xu et al. \citep{xu2023_25} propose an efficient differentiable tactile simulator that directly computes dense normal and shear force fields with a penalty-based contact model. For magnet-based tactile sensors, recent work \citep{han2026_32} discretizes the sensing pad into taxel-level rigid elements in MuJoCo \citep{todorov2012_66} and applies Poisson-effect convolution and force randomization to emulate 3-axis tactile readings. HydroelasticTouch \citep{leins2025_67} instead adopts hydroelastic contact to estimate smooth pressure distributions over tactile surfaces and integrates them into sensor outputs.

HydroShear \citep{dang2026_33} extends hydroelastic contact with signed-distance-based tracking of indenter surface displacements to model stick-slip transitions and path-dependent force and shear buildup under full SE(3) interactions. Its emphasis on force-field fidelity enables zero-shot transfer of tactile manipulation policies, with shear responses validated on GelSight Mini sensors. An alternative route combines contact-force signals with geometric representations of tactile interaction. TacMap \citep{su2026_19} pairs simulator-provided net contact forces and contact positions with geometry-consistent penetration-depth maps. Corresponding representations are extracted from real visuotactile images, bridging the sim-to-real gap without explicit optical rendering.

\emph{Multimodal Tactile Simulation.} Beyond individual modality sensing technologies, multimodal tactile simulation is emerging as an important research direction for contact-rich robot learning. Tactile Genesis \citep{chung2026_20} exemplifies this shift through a GPU-parallel platform that exposes binary contact, contact depth, per-taxel force/torque, elastomer marker displacement, geometry-aware proximity, contact audio, and temperature fields through a common configurable interface. Its support for varying sensor placement, resolution, and noise enables systematic comparisons of tactile representations and sensing layouts in dexterous manipulation. This direction broadens the objective from reproducing a single sensor's output to studying which combinations of mechanical, geometric, thermal, and acoustic cues are useful for a task. Developing efficient simulation with physically consistent cross-modal responses is therefore an important next step toward multimodal tactile learning and transferable manipulation policies.

\begin{table}[!htb]
\centering\caption{Comparison with existing tactile datasets and benchmarks. \textbf{M-S} is short for Multi-sensor, denoting whether multiple tactile sensor types or devices are used. \textbf{V-T} denotes the vision-based tactile data and \textbf{F-T} denotes the force-based tactile data. \textbf{M-M} is short for Multimodal, indicating whether the dataset contains additional modalities beyond tactile signals, such as vision, force, or text. \textbf{Align}. indicates whether the dataset supports corss-sensor alignment. \textbf{Granularity} describes the correspondence level of tactile data collection: Sample-level denotes paired observations from individual contact samples without controlled motion correspondence; Trajectory-level denotes task/action rollouts without guaranteed frame-wise alignment; Frame-level denotes controlled frame- or simulation-step-level correspondence; and Millisecond-level denotes explicit high-frequency timestamp alignment across heterogeneous tactile streams.}\label{tab:S2}
\setlength{\tabcolsep}{1.7pt}\renewcommand{\arraystretch}{1.14}
\scriptsize
\begin{adjustbox}{max totalsize={\linewidth}{.82\textheight}}
\begin{tabular}{>{\raggedright\arraybackslash}p{0.2159\linewidth}>{\centering\arraybackslash}p{0.0534\linewidth}>{\centering\arraybackslash}p{0.0534\linewidth}>{\centering\arraybackslash}p{0.0534\linewidth}>{\centering\arraybackslash}p{0.1041\linewidth}>{\centering\arraybackslash}p{0.0639\linewidth}>{\centering\arraybackslash}p{0.0745\linewidth}>{\centering\arraybackslash}p{0.1505\linewidth}>{\centering\arraybackslash}p{0.1505\linewidth}}
\toprule
\textbf{Dataset} & \textbf{M-S} & \textbf{V-T} & \textbf{F-T} & \textbf{Actions} & \textbf{M-M} & \textbf{Align.} & \textbf{Granularity} & \textbf{Scale} \\
\midrule
\multicolumn{9}{c}{\emph{Real-world tactile datasets/benchmark}} \\
VisGel \citep{li2019_50} & \(\times\) & \(\checkmark\) & \(\times\) & Press-only & \(\checkmark\) & \(\times\) & Sample-level & 3.0M frames \\
Touch and Go \citep{yang2022_52} & \(\times\) & \(\checkmark\) & \(\times\) & Press-only & \(\checkmark\) & \(\times\) & Sample-level & 246.0K frames \\
TVL \citep{fu2024_68} & \(\checkmark\) & \(\checkmark\) & \(\times\) & Press + Slide & \(\checkmark\) & \(\times\) & Sample-level & 44.0K pairs \\
TacQuad \citep{feng2025_37} & \(\checkmark\) & \(\checkmark\) & \(\checkmark\) & Press + Rotate & \(\checkmark\) & \(\checkmark\) & Frame-level\(^{\ast}\) & 72.6K frames \\
Touch100k \citep{cheng2025_51} & \(\checkmark\) & \(\checkmark\) & \(\times\) & Press-only & \(\checkmark\) & \(\times\) & Sample-level & 100.1K samples \\
FeelAnyForce \citep{shahidzadeh2025_53} & \(\times\) & \(\checkmark\) & \(\checkmark\) & Press-only & \(\checkmark\) & \(\times\) & Sample-level & 200K+ samples \\
ToucHD-Real \citep{feng2026_54} & \(\checkmark\) & \(\checkmark\) & \(\checkmark^{\ast}\) & Multi-action & \(\checkmark\) & \(\checkmark\) & Frame-level\(^{\ast}\) & 1.3M samples \\
TacBench \citep{higuera2025_55} & \(\checkmark\) & \(\checkmark\) & \(\checkmark^{\ast}\) & Multi-action & \(\checkmark^{\ast}\) & \(\times\) & Sample-level\(^{\ast}\) & 487.3K frames \\
\multicolumn{9}{c}{\emph{Simulation tactile datasets/benchmark}} \\
Tactile Gym 2.0~\citep{lin2022_59} & \(\checkmark\) & \(\checkmark\) & \(\times\) & Multi-action & \(\times\) & \(\times\) & Trajectory-level & -- \\
Tactile MNIST~\citep{schneider2026_69} & \(\times\) & \(\checkmark\) & \(\times\) & Press + Slide & \(\times\) & \(\times\) & Frame-level & 153.6K frames \\
ToucHD-Sim \citep{feng2026_54} & \(\checkmark\) & \(\checkmark\) & \(\times\) & Multi-action & \(\times\) & \(\checkmark\) & Frame-level & 1.1M frames \\
ManiFeel \citep{luu2026_70} & \(\checkmark\) & \(\checkmark\) & \(\checkmark^{\dagger}\) & Multi-action & \(\checkmark\) & \(\times\) & Trajectory-level & 142.5K frames \\
\textbf{Our dataset} & \(\checkmark\) & \(\checkmark\) & \(\checkmark\) & \textbf{Multi-action} & \(\checkmark\) & \(\checkmark\) & \textbf{Millisecond-level} & \textbf{1.5M frames} \\
\bottomrule
\end{tabular}
\end{adjustbox}
\par\smallskip\raggedright \textbf{Notes.} \(\checkmark\): fully available; \(\times\): unavailable; \(\ast\): partially available or subset-specific; \(^{\dagger}\): simulation-derived force distribution rather than real-measured force distribution.
\end{table}

\subsubsection{Tactile Dataset}

Tactile datasets are essential for learning touch representations, yet real-world collection is constrained by sensor heterogeneity, labor-intensive acquisition, and the difficulty of obtaining synchronized multimodal signals. A detailed comparison is provided in Table~\ref{tab:S2}.

VisGel \citep{li2019_50} provides synchronized visual--tactile observations collected through robotic touching for cross-modal prediction.

Touch and Go \citep{yang2022_52} collects paired tactile signals and egocentric videos from human exploration in natural environments, enabling visual-tactile representation learning on in-the-wild objects.

TVL \citep{fu2024_68} pairs tactile and visual observations with language descriptions, including human-collected pressing and sliding interactions.

Touch100k \citep{cheng2025_51} scales tactile-centric multimodal learning by pairing touch, vision, and language annotations, augmenting observations from Touch and Go and VisGel with multi-granularity descriptions of tactile sensations. FeelAnyForce \citep{shahidzadeh2025_53} provides paired tactile images, depth maps, and measured 3D force labels for contact-force estimation from GelSight Mini observations.

To address cross-sensor heterogeneity, AnyTouch \citep{feng2025_37} introduces TacQuad, an aligned multi-modal dataset across four visual-tactile sensors, and learns unified static-dynamic representations for cross-sensor transfer.

TacQuad includes tactile images and Tac3D deformation/force fields, with pressing and twisting interactions and fine-grained spatiotemporal correspondence in its controlled subset.

AnyTouch 2 \citep{feng2026_54} further extends this direction with a hierarchical tactile dataset named ToucHD, combining real and simulated data covering atomic actions, real-world manipulations, and touch--force paired data for dynamic tactile perception. TacBench \citep{higuera2025_55} standardizes the evaluation of tactile representations on real-world datasets across tasks including force estimation, slip detection, pose estimation, grasp stability, textile recognition, and manipulation policy learning.

Simulation tactile benchmarks complement real datasets by enabling scalable and reproducible evaluation. Tactile Gym 2.0 \citep{lin2022_59} provides simulation environments for multiple optical tactile sensors, supporting tasks such as object pushing, edge following, and surface following. Tactile MNIST \citep{schneider2026_69} provides a simulated active tactile perception benchmark using a GelSight Mini sensor model, together with a complementary real-world tactile dataset collected on 3D-printed digits. ManiFeel \citep{luu2026_70} provides a scalable simulated benchmark for supervised visual-tactile policy learning, with visual observations, tactile images, and simulated tactile force fields.

\subsection{Implementation Details}

\begin{figure}[!htb]
\centering
\includegraphics[width=\linewidth]{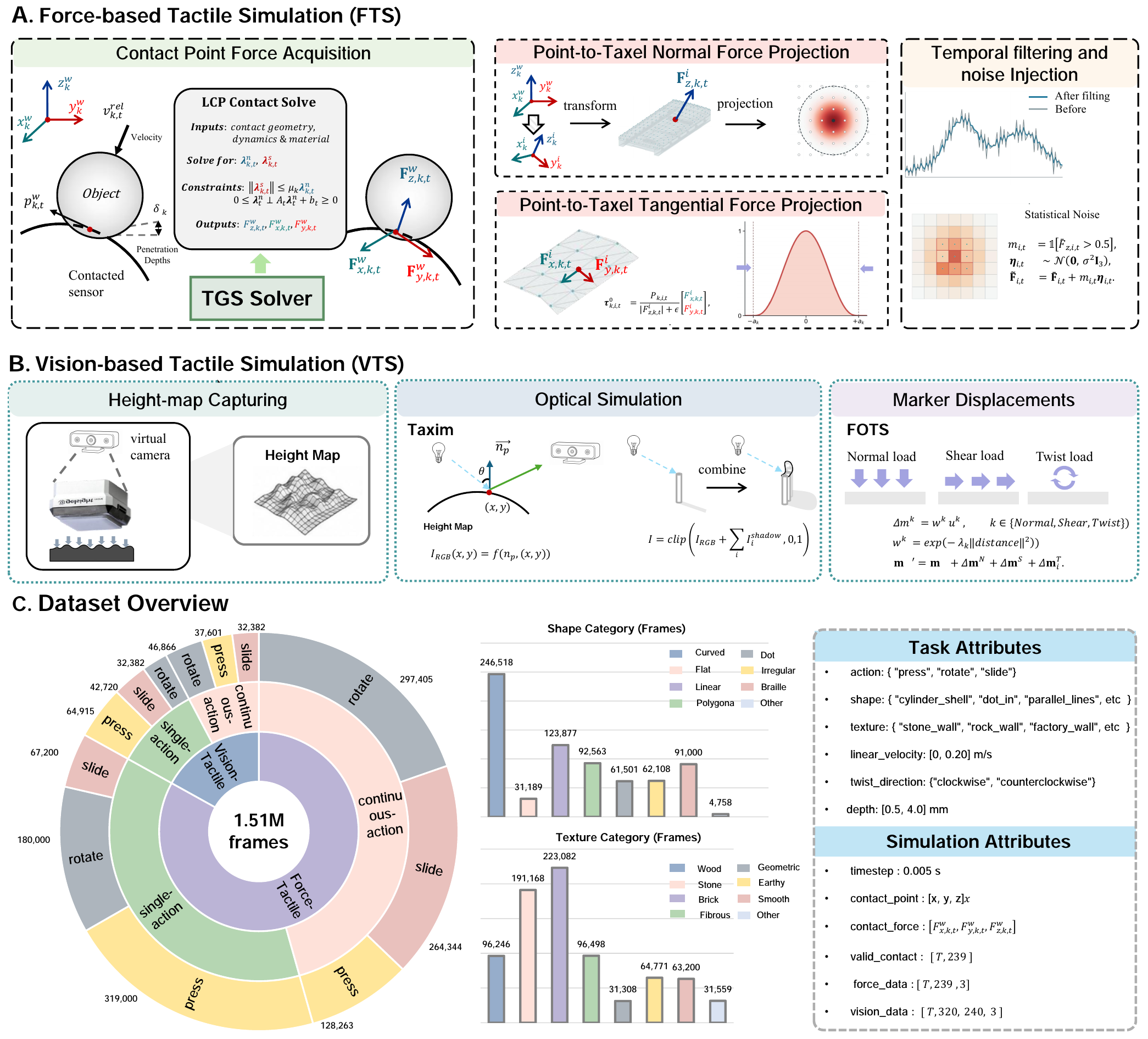}
\caption{\textbf{Overview of the TacDuo framework. (A)} Force-based Tactile Simulation, showing the sequential processing stages of Contact Point Force Acquisition, Point-to-Taxel Normal Force Projection, Point-to-Taxel Tangential Force Projection, and Temporal Filtering and Noise Injection. \textbf{(B)} Vision-based Tactile Simulation, comprising Height-map Capturing, Optical Simulation, and Marker Displacements. \textbf{(C)} Dataset statistics, including frame counts, dataset split, object categories and interaction types.}\label{fig:S1}
\end{figure}

\subsubsection{Details of Force Simulation}

This appendix specifies the contact constraints, coordinate transformations, force projection, and signal processing used by the force-tactile simulator. The contact equations give a reduced constraint-level description; they are not an exact algebraic specification of all PhysX TGS implementation details.

\emph{Contact-Point Force Acquisition.} At simulation step \(t\), the contact geometry is represented as

\begin{equation}\label{eq:S1}
\adjustbox{max width=.91\linewidth}{$\displaystyle \mathcal{Q}_{t} = \left\{ \left( \mathbf{p}_{k,t}^{w},\mathbf{n}_{k,t}^{w},\delta_{k,t} \right) \right\}_{k = 1}^{K_{t}},\quad\quad\delta_{k,t} = max( - s_{k,t},0),$}
\end{equation}

where \(\mathbf{p}_{k,t}^{w}\) and \(\mathbf{n}_{k,t}^{w}\) are the world-frame contact position and unit normal, respectively, and \(s_{k,t}\) is the signed separation reported by PhysX. Thus, \(\delta_{k,t}\) denotes penetration depth rather than signed separation~\citep{corporation2024_71}.

Let \(\mathbf{\lambda}_{t}^{n} = \lbrack\lambda_{1,t}^{n},\ldots,\lambda_{K_{t},t}^{n}\rbrack^{\mathsf{T}}\) contain the scalar normal impulses. A reduced normal contact problem is

\begin{equation}\label{eq:S2}
\adjustbox{max width=.91\linewidth}{$\displaystyle \begin{aligned}
\mathbf{\lambda}_{t}^{n} & \geq 0, \\
\mathbf{w}_{t} = \mathbf{A}_{t}\mathbf{\lambda}_{t}^{n} + \mathbf{b}_{t} & \geq 0, \\
(\mathbf{\lambda}_{t}^{n})^{\mathsf{T}}\mathbf{w}_{t} & = 0,\quad\quad\mathbf{A}_{t} = \mathbf{J}_{n,t}\mathbf{M}^{- 1}\mathbf{J}_{n,t}^{\mathsf{T}}.
\end{aligned}$}
\end{equation}

Here \(\mathbf{J}_{n,t}\) is the normal contact Jacobian, \(\mathbf{M}\) is the generalized mass and inertia matrix, and \(\mathbf{A}_{t}\) is the contact-space inverse mass matrix. The vector \(\mathbf{b}_{t}\) contains the pre-solve normal relative velocity and the velocity bias used for penetration correction, with restitution included when enabled. The residual \(\mathbf{w}_{t}\) represents the post-solve normal velocity relative to the prescribed target in this reduced formulation. Complementarity permits a positive normal impulse only when the corresponding residual is zero.

Tangential impulses satisfy the idealized Coulomb bound

\begin{equation}\label{eq:S3}
\adjustbox{max width=.91\linewidth}{$\displaystyle \left. \parallel\mathbf{\lambda}_{k,t}^{s} \right.\parallel_{2} \leq \mu_{k}\lambda_{k,t}^{n},$}
\end{equation}

where \(\mu_{k}\) is the contact friction coefficient. PhysX uses TGS to iteratively resolve contact and friction constraints while accounting for motion within the simulation step~\citep{corporation2024_41}. Equations~S2--S3 summarize the unilateral and frictional constraints; the normal LCP alone does not describe the complete coupled friction solve.

For impulses accumulated over a simulation step of duration \(\Delta t\), the corresponding time-averaged force components are

\begin{equation}\label{eq:S4}
\adjustbox{max width=.91\linewidth}{$\displaystyle \mathbf{F}_{k,t}^{n,w} = \frac{\lambda_{k,t}^{n}}{\Delta t}\mathbf{n}_{k,t}^{w},\quad\quad\mathbf{F}_{k,t}^{s,w} = \frac{\mathbf{T}_{k,t}^{w}\mathbf{\lambda}_{k,t}^{s}}{\Delta t},$}
\end{equation}

where the columns of \(\mathbf{T}_{k,t}^{w} \in \mathbb{R}^{3 \times 2}\) form a world-frame tangent basis. Force directions are taken consistently for the sensing body. The mapper receives

\begin{equation}\label{eq:S5}
\adjustbox{max width=.91\linewidth}{$\displaystyle \mathcal{C}_{t} = \left\{ \left( \mathbf{p}_{k,t}^{w},\mathbf{F}_{k,t}^{n,w},\mathbf{F}_{k,t}^{s,w} \right) \right\}_{k = 1}^{K_{t}},\quad\quad\mathbf{F}_{k,t}^{w} = \mathbf{F}_{k,t}^{n,w} + \mathbf{F}_{k,t}^{s,w}.$}
\end{equation}

\emph{Point-to-Taxel Force Projection.} Let \(\mathcal{G = \{}T_{i}\}_{i = 1}^{N}\) denote the taxel grid, where \(T_{i} = (R_{i},\mathbf{t}_{i}) \in SE(3)\) is the pose of taxel frame \(i\) in the sensor frame. With \((R_{W},\mathbf{t}_{W})\) denoting the world-to-sensor transformation, contact positions and total forces are represented locally as

\begin{equation}\label{eq:S6}
\adjustbox{max width=.91\linewidth}{$\displaystyle \begin{aligned}
\mathbf{p}_{k,t}^{i} & = R_{i}^{\mathsf{T}}\left( R_{W}\mathbf{p}_{k,t}^{w} + \mathbf{t}_{W} - \mathbf{t}_{i} \right), \\
\mathbf{F}_{k,t}^{i} & = R_{i}^{\mathsf{T}}R_{W}\mathbf{F}_{k,t}^{w}, \\
\mathbf{p}_{k,t}^{i} & = \lbrack x_{k,t}^{i},y_{k,t}^{i},z_{k,t}^{i}\rbrack^{\mathsf{T}}, \\
\mathbf{F}_{k,t}^{i} & = \lbrack F_{x,k,t}^{i},F_{y,k,t}^{i},F_{z,k,t}^{i}\rbrack^{\mathsf{T}}.
\end{aligned}$}
\end{equation}

The spatial kernel uses the tangent-plane offsets \(x_{k,t}^{i}\) and \(y_{k,t}^{i}\); the normal offset \(z_{k,t}^{i}\) does not enter its radial distance. These transformations change coordinate representations without changing the physical force.

The normal-force magnitude used to determine the spreading radius is \(F_{k,t}^{n} = \parallel \mathbf{F}_{k,t}^{n,w} \parallel_{2}\). The Hertzian-inspired projection is

\begin{equation}\label{eq:S7}
\adjustbox{max width=.91\linewidth}{$\displaystyle \begin{aligned}
\rho_{k,i,t} & = \sqrt{(x_{k,t}^{i})^{2} + (y_{k,t}^{i})^{2}}, \\
a_{k,t}^{0} & = \left( \frac{3F_{k,t}^{n}R}{4E^{\ast}} \right)^{1/3}, \\
a_{k,t} & = a_{\max}\tanh\left( \lambda\frac{a_{k,t}^{0}}{a_{\max}} \right), \\
P_{k,i,t} & = \frac{(\gamma + 1)|F_{z,k,t}^{i}|}{\pi a_{k,t}^{2}}\left\lbrack 1 - \left( \frac{\rho_{k,i,t}}{a_{k,t}} \right)^{2} \right\rbrack_{+}^{\gamma}, \\
F_{z,k,i,t}^{w \rightarrow i} & = A_{i}P_{k,i,t}.
\end{aligned}$}
\end{equation}

Here \(E^{\ast}\) is the effective elastic modulus, \(R\) is the equivalent curvature radius, \(a_{\max}\) caps the support radius, and \(\lambda\) controls its small-load growth. Unlike the impulse symbols \(\lambda^{n}\) and \(\mathbf{\lambda}^{s}\), the unadorned \(\lambda\) is a fixed spreading parameter. The radius depends on contact \(k\) rather than taxel \(i\), whereas the local force projection and distance depend on both. The pressure formula applies to compressive loading, with \(|F_{z,k,t}^{i}|\) denoting its nonnegative magnitude; tensile local projections should be excluded rather than made compressive by an absolute value. The normal output is reported as a positive compression magnitude.

The operator \(\lbrack q\rbrack_{+} = max(q,0)\) enforces compact support, and \(A_{i}\) is the taxel area. We use \(\gamma = 3\) as a localization parameter. The classical Hertz pressure shape is recovered at \(\gamma = 1/2\); the modified exponent and saturated radius are phenomenological extensions~\citep{hertz1882_42,johnson1985_43}. For a planar patch with a common normal and constant projected loading, the pressure prefactor normalizes the continuous-area integral. Finite taxel sampling, truncated support, and varying local orientations on curved surfaces prevent a general claim of exact global load conservation. Zero-load contacts contribute zero force, avoiding evaluation at zero radius.

For the tangential response, the pressure-weighted stress and its local friction bound are

\begin{equation}\label{eq:S8}
\adjustbox{max width=.91\linewidth}{$\displaystyle \begin{aligned}
\mathbf{\tau}_{k,i,t}^{0} & = \frac{P_{k,i,t}}{|F_{z,k,t}^{i}| + \epsilon_{F}}\begin{bmatrix}
F_{x,k,t}^{i} \\
F_{y,k,t}^{i}
\end{bmatrix}, \\
\mathbf{\tau}_{k,i,t} & = \mathbf{\tau}_{k,i,t}^{0}\min\left( 1,\frac{\mu P_{k,i,t}}{\parallel \mathbf{\tau}_{k,i,t}^{0} \parallel_{2} + \epsilon_{\tau}} \right), \\
\begin{bmatrix}
F_{x,k,i,t}^{w \rightarrow i} \\
F_{y,k,i,t}^{w \rightarrow i}
\end{bmatrix} & = A_{i}\mathbf{\tau}_{k,i,t}.
\end{aligned}$}
\end{equation}

Here \(\mu\) is the mapper's surface friction coefficient, and \(\epsilon_{F}\) and \(\epsilon_{\tau}\) are small numerical stabilizers with force and stress units, respectively. This instantaneous approximation is motivated by brush and frictional contact formulations~\citep{mindlin1949_44,mindlin1953_45,deur2004_46}; it does not simulate bristle deformation or history-dependent partial slip. The per-contact contributions are accumulated as

\begin{equation}\label{eq:S9}
\adjustbox{max width=.91\linewidth}{$\displaystyle \mathbf{F}_{i,t} = A_{i}\sum_{k = 1}^{K_{t}}\begin{bmatrix}
\tau_{k,i,t}^{x} \\
\tau_{k,i,t}^{y} \\
P_{k,i,t}
\end{bmatrix}.$}
\end{equation}

\emph{Temporal Filtering and Noise Injection.} Exponential temporal smoothing is applied independently to each taxel:

\begin{equation}\label{eq:S10}
\adjustbox{max width=.91\linewidth}{$\displaystyle {\bar{\mathbf{F}}}_{i,t} = \alpha\mathbf{F}_{i,t} + (1 - \alpha){\bar{\mathbf{F}}}_{i,t - 1},\quad\quad 0 < \alpha \leq 1,$}
\end{equation}

with the filtered state initialized to zero before contact. Smaller \(\alpha\) produces stronger smoothing and a slower response. The final output is

\begin{equation}\label{eq:S11}
\adjustbox{max width=.91\linewidth}{$\displaystyle {\widetilde{\mathbf{F}}}_{i,t} = {\bar{\mathbf{F}}}_{i,t} + \mathbf{m}_{i,t} \odot \mathbf{\eta}_{i,t},\quad\quad\mathbf{\eta}_{i,t} \sim {\widehat{\mathcal{D}}}_{real},$}
\end{equation}

where \(\mathbf{m}_{i,t}\) is a component-wise activation mask and \({\widehat{\mathcal{D}}}_{real}\) denotes the noise model calibrated from ObjTac recordings~\citep{cheng2026_10}. Calibration from real recordings refers to the noise statistics used by the model and does not require direct resampling of recorded noise traces.

Here we provide the additional constraint-level details needed to interpret the LCP/TGS solve. The notation follows the main text, and implementation-specific solver parameters are not assumed to be exposed by the tensor interface.

For the \(K_{t}\) contacts at time step \(t\), let \(\mathbf{u}_{t}^{-}\) denote the pre-solve generalized velocity, \(\mathbf{J}_{n,t}\) the stacked normal contact Jacobian, and \(\mathbf{M}^{- 1}\) the generalized inverse mass matrix. The pre-solve normal relative-velocity vector is

\begin{equation}\label{eq:S12}
\adjustbox{max width=.91\linewidth}{$\displaystyle \mathbf{v}_{t}^{sep, -} = \mathbf{J}_{n,t}\mathbf{u}_{t}^{-}.$}
\end{equation}

The penetration depths enter the stabilization term through a target separating velocity \(\mathbf{v}_{t}^{tar}(\mathbf{\delta}_{t})\). Consequently, the bias vector in the normal contact problem is written as

\begin{equation}\label{eq:S13}
\adjustbox{max width=.91\linewidth}{$\displaystyle \mathbf{b}_{t} = \mathbf{v}_{t}^{sep, -} - \mathbf{v}_{t}^{tar}(\mathbf{\delta}_{t}),\quad\quad\mathbf{A}_{t} = \mathbf{J}_{n,t}\mathbf{M}^{- 1}\mathbf{J}_{n,t}^{\mathsf{T}}.$}
\end{equation}

The exact form of \(\mathbf{v}_{t}^{tar}\) depends on the selected PhysX stabilization and restitution settings; its role is to account for the penetration correction in \(\mathbf{b}_{t}\).

Let \(\mathbf{\lambda}_{t}^{n}\) collect the normal impulses. The normal contact solve is the linear complementarity problem

\begin{equation}\label{eq:S14}
\adjustbox{max width=.91\linewidth}{$\displaystyle \mathbf{\lambda}_{t}^{n} \geq \mathbf{0},\quad\quad\mathbf{A}_{t}\mathbf{\lambda}_{t}^{n} + \mathbf{b}_{t} \geq \mathbf{0},\quad\quad(\mathbf{\lambda}_{t}^{n})^{\mathsf{T}}\left( \mathbf{A}_{t}\mathbf{\lambda}_{t}^{n} + \mathbf{b}_{t} \right) = 0.$}
\end{equation}

The three conditions enforce non-negative normal impulses, admissible post-solve separation, and complementarity between an active constraint and its impulse. For each contact, the tangential impulse \(\mathbf{\lambda}_{k,t}^{s} \in \mathbb{R}^{2}\) is restricted by the Coulomb cone

\begin{equation}\label{eq:S15}
\adjustbox{max width=.91\linewidth}{$\displaystyle \left. \parallel\mathbf{\lambda}_{k,t}^{s} \right.\parallel_{2} \leq \mu_{k}\lambda_{k,t}^{n}.$}
\end{equation}

PhysX solves the coupled normal and tangential constraints with temporal Gauss--Seidel (TGS). At each temporal substep, it visits the contact rows, updates the impulse associated with the current constraint, and projects the result onto the admissible set. At the constraint level, a normal row update can be represented by

\begin{equation}\label{eq:S16}
\adjustbox{max width=.91\linewidth}{$\displaystyle \lambda_{k,t}^{n\, new} = max\left\lbrack 0,\lambda_{k,t}^{n\, old} - \frac{(\mathbf{A}_{t}\mathbf{\lambda}_{t}^{n} + \mathbf{b}_{t})_{k}}{(\mathbf{A}_{t})_{kk}} \right\rbrack,$}
\end{equation}

where the residual is evaluated using the most recently updated impulses. Tangential updates are performed analogously and projected to the disk in Eq.~\ref{eq:S15}. Repeating these projected updates over the TGS temporal substeps yields the solved impulses, which are converted to the world-frame normal and tangential forces in the main text \citep{corporation2024_41}.

For clarity, Table~\ref{tab:S3} summarizes the main symbols and notation used throughout this manuscript.

\begin{table}[!htb]
\centering\caption{Notation used in the Force-based tactile simulation.}\label{tab:S3}
\setlength{\tabcolsep}{1.7pt}\renewcommand{\arraystretch}{1.14}
\footnotesize
\begin{adjustbox}{max totalsize={\linewidth}{.82\textheight}}
\begin{tabular}{>{\raggedright\arraybackslash}p{0.2562\linewidth}>{\raggedright\arraybackslash}p{0.7182\linewidth}}
\toprule
\textbf{Symbol} & \textbf{Description} \\
\midrule
\(\mathcal{Q}_{t}\) & Raw contact information returned by PhysX at simulation step \(t\). \\
\(K_{t}\) & Number of contact points detected at simulation step \(t\). \\
\(\mathbf{p}_{k,t}^{w}\) & Position of contact point \(k\) in the world frame. \\
\(\mathbf{n}_{k,t}^{w}\) & Unit contact normal at contact point \(k\) in the world frame. \\
\(\delta_{k,t}\) & Penetration depth at contact point \(k\). \\
\(\mathbf{\lambda}_{t}^{n}\) & Vector of normal contact impulses for all contact points. \\
\(\lambda_{k,t}^{n}\) & Scalar normal impulse at contact point \(k\). \\
\(\mathbf{\lambda}_{k,t}^{s}\) & Tangential impulse vector at contact point \(k\). \\
\(\mathbf{J}_{n,t}\) & Normal contact Jacobian matrix at simulation step \(t\). \\
\(\mathbf{M}\) & Rigid-body mass and inertia matrix. \\
\(\mathbf{A}_{t}\) & Contact-space inverse mass matrix. \\
\(\mathbf{b}_{t}\) & LCP bias vector containing the pre-solve relative velocity and penetration-correction term. \\
\(\mathbf{T}_{k,t}^{w}\) & Matrix mapping local tangential components at contact \(k\) to the world frame. \\
\(\mathbf{F}_{k,t}^{n,w}\) & Normal contact force at contact point \(k\) in the world frame. \\
\(\mathbf{F}_{k,t}^{s,w}\) & Tangential contact force at contact point \(k\) in the world frame. \\
\(\mathbf{F}_{k,t}^{w}\) & Total contact force at contact point \(k\) in the world frame. \\
\(\mathcal{C}_{t}\) & Set of contact positions and contact-force components used for tactile projection. \\
\(\mathcal{G}\) & Set of taxel reference frames defining the tactile sensor grid. \\
\(T_{i} = (R_{i},\mathbf{t}_{i})\) & Pose of taxel frame \(i\) with respect to the sensor frame. \\
\(R_{W},\mathbf{t}_{W}\) & Rotation and translation of the world-to-sensor coordinate transformation. \\
\(\mathbf{p}_{k,t}^{i}\) & Position of contact point \(k\) represented in the local frame of taxel \(i\). \\
\(\mathbf{F}_{k,t}^{i}\) & Contact force at contact point \(k\) represented in the local frame of taxel \(i\). \\
\(x_{k,t}^{i},y_{k,t}^{i},z_{k,t}^{i}\) & Local coordinates of contact point \(k\) in taxel frame \(i\). \\
\(F_{x,k,t}^{i},F_{y,k,t}^{i},F_{z,k,t}^{i}\) & Local force components of contact point \(k\) in taxel frame \(i\). \\
\(\rho_{k,i,t}\) & In-plane distance between contact point \(k\) and the center of taxel \(i\). \\
\(a_{k,t}^{0}\) & Nominal contact radius estimated from the local normal force. \\
\(a_{k,t}\) & Saturated effective support radius of the force-spreading distribution. \\
\(P_{k,i,t}\) & Normal pressure induced by contact point \(k\) at taxel \(i\). \\
\(A_{i}\) & Effective sensing area of taxel \(i\). \\
\(\mathbf{\tau}_{k,i,t}^{0}\) & Unconstrained tangential stress induced by contact point \(k\) at taxel \(i\). \\
\(\mathbf{\tau}_{k,i,t}\) & Tangential stress after enforcing the local Coulomb friction bound. \\
\(F_{x,k,i,t}^{w \rightarrow i}\) & Tangential force contribution along the local \(x\)-axis from contact \(k\) to taxel \(i\). \\
\(F_{y,k,i,t}^{w \rightarrow i}\) & Tangential force contribution along the local \(y\)-axis from contact \(k\) to taxel \(i\). \\
\(F_{z,k,i,t}^{w \rightarrow i}\) & Normal force contribution from contact \(k\) to taxel \(i\). \\
\(\mathbf{F}_{i,t}\) & Accumulated three-axis contact force at taxel \(i\) and simulation step \(t\). \\
\({\bar{\mathbf{F}}}_{i,t}\) & Temporally filtered taxel force. \\
\({\widehat{\mathcal{D}}}_{real}\) & Empirical sensor-noise distribution estimated from real force-tactile recordings. \\
\(\mathbf{\eta}_{i,t}\) & Noise sample drawn for taxel \(i\) at simulation step \(t\). \\
\(\mathbf{m}_{i,t}\) & Activation mask controlling noise injection for taxel \(i\). \\
\({\widetilde{\mathbf{F}}}_{i,t}\) & Final simulated tactile-force output after temporal filtering and noise injection. \\
\bottomrule
\end{tabular}
\end{adjustbox}
\end{table}

\subsubsection{Details of Dataset Construction}

\begin{figure}[!htb]
\centering
\includegraphics[width=\linewidth]{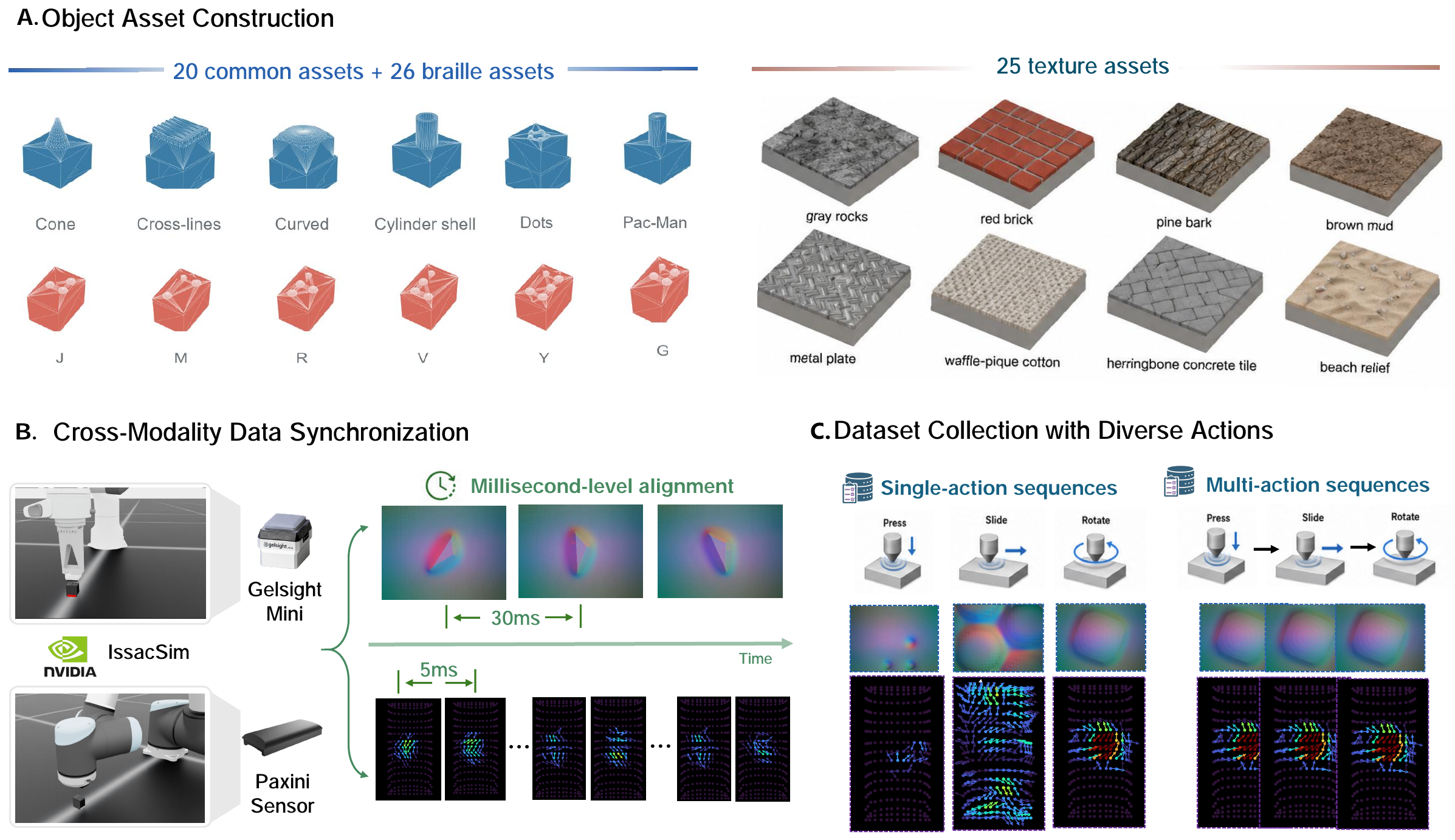}
\caption{\textbf{Dataset assets and synchronized data collection.} \textbf{(A) Object asset construction.} Shape and texture models are collected and organized to provide diverse geometric and surface variations. \textbf{(B) Cross-modal data synchronization.} Vision-based tactile and force-based tactile streams are synchronized with the corresponding object identity, interaction state, contact information, pose, velocity, and simulation timestamp. \textbf{(C) Diverse interaction action.} The dataset includes three interaction modes, namely pressing, rotating, and sliding, performed across different shapes and textures.}\label{fig:S2}
\end{figure}

The dataset overview is illustrated in Fig.~\ref{fig:S2}. We visualize the 20 common STL shapes, 26 custom Braille-like patterns and 25 texture sets in Fig.~\ref{fig:S2}A. Cross-modal data synchronization for two modality and diverse actions are illustrated in Fig.~\ref{fig:S2}B-C.

\subsubsection{Details of Tactile Representation Networks}

\begin{figure}[!htb]
\centering
\includegraphics[width=\linewidth]{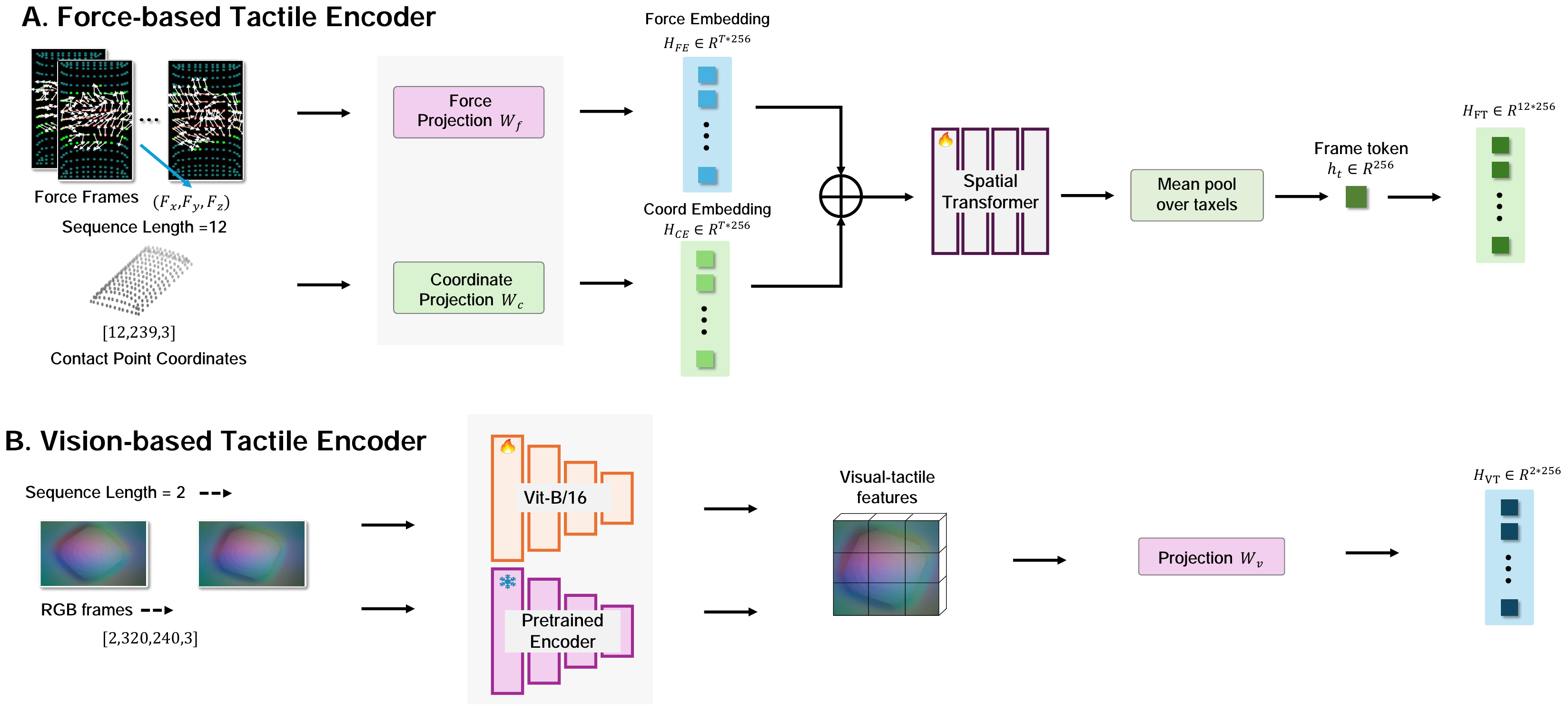}
\caption{\textbf{Tactile encoder architectures. (A)} force and coordinate embedding, spatial Transformer encoding, and taxel-wise mean pooling for force-based tactile inputs. \textbf{(B)} visual feature extraction and projection for RGB tactile inputs.}\label{fig:S3}
\end{figure}

\emph{Force-based Tactile Encoder.} The architecture is illustrated in Fig.~\ref{fig:S3}A. Given a sequence of three-axis taxel forces and the corresponding 3D taxel coordinates, the force and coordinate vectors are separately projected into a 256-dimensional embedding space. Their sum is processed by a three-layer spatial Transformer with eight attention heads and a feed-forward width of 1,024. For each time step, the resulting taxel tokens are mean-pooled across taxels to obtain a single 256-dimensional feature, yielding a sequence of frame-level force-based tactile representations.

\emph{Vision-based Tactile Encoder.} The network structure is illustrated in Fig.~\ref{fig:S3}B. Each tactile RGB frame is resized to \(224 \times 224\) and first processed by a visual feature extractor. In the default implementation, this extractor is a ViT-B/16 backbone with 12 Transformer blocks, a 768-dimensional hidden representation and a 3,072-dimensional feed-forward layer in each block; its classification head is removed. The resulting frame feature is projected using a \(768 \rightarrow 256\) linear layer followed by LayerNorm and ReLU. This visual front-end can be replaced by a frozen pretrained encoder, such as the UniVTac ResNet encoder or the AnyTouch CLIP-based tactile encoder, while preserving the same 256-dimensional output representation.

\emph{Train-Test Split.} We train all methods on the controlled-action split, where each sequence is collected from an isolated tactile interaction type, i.e., \emph{press}, \emph{slide}, or \emph{rotate}. All methods are evaluated under the same label space for action, shape, texture, and dynamics-related targets. To avoid evaluating models only on overly clean single-action distributions, we use the continuous-interaction split as the held-out evaluation set. In this split, multiple contact modes are composed within continuous trajectories, causing the contact location, indentation depth, sliding displacement, and rotational state to vary over time. This design provides a more challenging protocol for testing whether tactile representations learned from controlled interactions can generalize to temporally evolving contact dynamics.

\emph{Encoder Training Loss.} All task-level loss coefficients are set to one.

Here, the depth and linear-velocity losses are not amplified or attenuated by additional task-specific weights. Their numerical scales are controlled by standardizing the regression targets before loss computation. The normalization statistics are computed from the training set only. For a sample \(i\) and temporal index \(t\), the press-depth target is standardized as

\begin{equation}\label{eq:S17}
\adjustbox{max width=.91\linewidth}{$\displaystyle {\widetilde{d}}_{i,t} = \frac{d_{i,t} - \mu_{d}}{\sigma_{d} + \epsilon},$}
\end{equation}

where \(d_{i,t}\) is the press depth, and \(\mu_{d}\) and \(\sigma_{d}\) denote the training-set mean and standard deviation. The three-dimensional linear velocity is standardized component-wise:

\begin{equation}\label{eq:S18}
\adjustbox{max width=.91\linewidth}{$\displaystyle {\widetilde{\mathbf{v}}}_{i,t} = \frac{\mathbf{v}_{i,t} - \mathbf{\mu}_{v}}{\mathbf{\sigma}_{v} + \epsilon},$}
\end{equation}

where \(\mathbf{v}_{i,t} \in \mathbb{R}^{3}\) is the linear velocity, and \(\mathbf{\mu}_{v},\mathbf{\sigma}_{v} \in \mathbb{R}^{3}\) contain the corresponding component-wise training-set statistics. The regression losses are computed in the standardized space. The depth loss is evaluated over the valid set:

\begin{equation}\label{eq:S19}
\adjustbox{max width=.91\linewidth}{$\displaystyle \mathcal{L}_{depth} = \frac{1}{|\mathcal{M}_{d}|}\sum_{(i,t) \in \mathcal{M}_{d}}^{}\left( {\widehat{\widetilde{d}}}_{i,t} - {\widetilde{d}}_{i,t} \right)^{2}.$}
\end{equation}

where \(\mathcal{M}_{d}\) includes only finite targets within the valid range \(\lbrack 0,0.015\rbrack\) (unit: m) :

\begin{equation}\label{eq:S20}
\adjustbox{max width=.91\linewidth}{$\displaystyle \mathcal{M}_{d} = \left\{ (i,t)\, \middle| \, d_{i,t}\ \text{is finite,}\quad 0 \leq d_{i,t} \leq 0.015 \right\},$}
\end{equation}

The linear-velocity loss is evaluated over all valid temporal steps and the three velocity components:

\begin{equation}\label{eq:S21}
\adjustbox{max width=.91\linewidth}{$\displaystyle \mathcal{L}_{lv} = \frac{1}{3|\mathcal{M}_{v}|}\sum_{(i,t) \in \mathcal{M}_{v}}^{}\left. \parallel{\widehat{\widetilde{\mathbf{v}}}}_{i,t} - {\widetilde{\mathbf{v}}}_{i,t} \right.\parallel_{2}^{2},$}
\end{equation}

where \(\mathcal{M}_{v}\) denotes the set of valid linear-velocity entries.

For evaluation, the predicted standardized values are transformed back to physical units:

\begin{equation}\label{eq:S22}
\adjustbox{max width=.91\linewidth}{$\displaystyle {\widehat{d}}_{i,t} = {\widehat{\widetilde{d}}}_{i,t}(\sigma_{d} + \epsilon) + \mu_{d},$}
\end{equation}

\begin{equation}\label{eq:S23}
\adjustbox{max width=.91\linewidth}{$\displaystyle {\widehat{\mathbf{v}}}_{i,t} = {\widehat{\widetilde{\mathbf{v}}}}_{i,t} \odot (\mathbf{\sigma}_{v} + \epsilon) + \mathbf{\mu}_{v}.$}
\end{equation}

The reported press-depth and linear-velocity RMSE values are then computed after this inverse transformation, using millimetres and metres per second, respectively.

\emph{Compared Methods.} To evaluate our proposed tactile representation models, we also introduce pretrained visual-tactile baselines, including AnyTouch~\citep{feng2025_37} and UniVTac~\citep{chen2026_38}. We freeze the pretrained tactile backbone and train a lightweight task adapter consisting of a projection layer, a temporal aggregation module, and task-specific prediction heads. After finetuning, the pretrained tactile models can process our simulated dataset.

\subsubsection{Details of Super-Resolution Models}

\emph{Network Formulation and Optimization} \textbf{Feature Embedding:} For each taxel, the coordinate and force measurements are encoded into separate context tokens for coarse prediction and fine generation. The embeddings are computed as

\begin{equation}\label{eq:S24}
\adjustbox{max width=.91\linewidth}{$\displaystyle \begin{aligned}
\mathbf{emb}_{i}^{(c)} & = \phi\left( E_{c}^{(c)}(\mathbf{C}_{i}) + E_{z}^{(c)}(F_{i}^{z}) \right), \\
\mathbf{emb}_{i}^{(f)} & = \phi\left( E_{c}^{(f)}(\mathbf{C}_{i}) + E_{xy}(\mathbf{F}_{i}^{xy}) + E_{z}^{(f)}(F_{i}^{z}) \right),
\end{aligned}$}
\end{equation}

where \(\mathbf{F}_{i}^{xy} = (F_{i}^{x},F_{i}^{y})\), the \(E( \cdot )\) terms denote linear projection layers, and \(\phi( \cdot )\) is the SiLU activation. The resulting context sets are denoted by \(\mathbf{Emb}^{(c)} = \{\mathbf{emb}_{i}^{(c)}\}_{i = 1}^{N}\) and \(\mathbf{Emb}^{(f)} = \{\mathbf{emb}_{i}^{(f)}\}_{i = 1}^{N}\), respectively.

\textbf{Coarse-to-Fine Generation:} The coarse U-Net predicts a contact-location mask from the background image and coarse context:

\begin{equation}\label{eq:S25}
\adjustbox{max width=.91\linewidth}{$\displaystyle \mathbf{M}^{(c)} = G_{\theta}^{(c)}\left( \lbrack\mathbf{B},\mathbf{0}\rbrack,\mathbf{Emb}^{(c)} \right),$}
\end{equation}

where \(\lbrack \cdot , \cdot \rbrack\) denotes channel-wise concatenation and \(\mathbf{0}\) is a zero residual image. The fine U-Net then predicts the flow velocity conditioned on the current residual state, background image, coarse mask, time step, and fine-grained context:

\begin{equation}\label{eq:S26}
\adjustbox{max width=.91\linewidth}{$\displaystyle \mathbf{v}_{\theta} = G_{\theta}^{(f)}\left( \lbrack\mathbf{x}_{t},\mathbf{B},\mathbf{M}^{(c)}\rbrack,t,\mathbf{Emb}^{(f)} \right).$}
\end{equation}

\textbf{Residual Reconstruction:} Given the ground-truth tactile image \(\mathbf{I}\), the target residual is defined as

\begin{equation}\label{eq:S27}
\adjustbox{max width=.91\linewidth}{$\displaystyle \mathbf{R}^{\ast} = \mathbf{I} - \mathbf{B}.$}
\end{equation}

The final reconstructed tactile image is obtained by adding the generated residual to the background image and clipping the result to the valid intensity range:

\begin{equation}\label{eq:S28}
\adjustbox{max width=.91\linewidth}{$\displaystyle \widehat{\mathbf{I}} = clip\left( \mathbf{B} + \widehat{\mathbf{R}} \right).$}
\end{equation}

\textbf{Training Objective:} During training, the time step is sampled uniformly from \(\lbrack 0,1\rbrack\), and the initial residual state is sampled from a standard Gaussian distribution. The intermediate state is constructed by linear interpolation between the noise and target residuals:

\begin{equation}\label{eq:S29}
\adjustbox{max width=.91\linewidth}{$\displaystyle \mathbf{x}_{0}\mathcal{\sim N(}\mathbf{0},\mathbf{I}_{id}),\quad\quad t\mathcal{\sim U(}0,1),$}
\end{equation}

\begin{equation}\label{eq:S30}
\adjustbox{max width=.91\linewidth}{$\displaystyle \mathbf{x}_{t} = (1 - t)\mathbf{x}_{0} + t\mathbf{R}^{\ast},$}
\end{equation}

where \(\mathbf{I}_{id}\) denotes the identity covariance matrix. The predicted velocity is used to estimate the target residual in a single step:

\begin{equation}\label{eq:S31}
\adjustbox{max width=.91\linewidth}{$\displaystyle {\widehat{\mathbf{R}}}_{t} = \mathbf{x}_{t} + (1 - t)\mathbf{v}_{\theta}.$}
\end{equation}

The corresponding intermediate image prediction is

\begin{equation}\label{eq:S32}
\adjustbox{max width=.91\linewidth}{$\displaystyle {\widehat{\mathbf{I}}}_{t} = \mathbf{B} + {\widehat{\mathbf{R}}}_{t}.$}
\end{equation}

The overall training objective combines the image reconstruction losses, contact-location mask supervision, and feature-level supervision:

\begin{equation}\label{eq:S33}
\adjustbox{max width=.91\linewidth}{$\displaystyle \begin{aligned}
\mathcal{L =} & \mathcal{L}_{1} + \mathcal{L}_{mse} + \lambda_{mask}\mathcal{L}_{mask} + \lambda_{feat}\mathcal{L}_{feat},
\end{aligned}$}
\end{equation}

where \(\mathcal{L}_{1}\) and \(\mathcal{L}_{mse}\) measure image reconstruction errors, \(\mathcal{L}_{mask}\) supervises the predicted contact-location mask, and \(\mathcal{L}_{feat}\) aligns the encoded features of the reconstructed and ground-truth tactile images. The coefficients \(\lambda_{mask}\) and \(\lambda_{feat}\) balance the contributions of the auxiliary losses.

\textbf{Inference Procedure:} At inference time, the residual state is initialized with Gaussian noise and progressively refined using Euler integration. For \(T\) integration steps, the step size is \(\Delta t = 1/T\), and the update at step \(k\) is

\begin{equation}\label{eq:S34}
\adjustbox{max width=.91\linewidth}{$\displaystyle \begin{aligned}
\mathbf{x}_{k + 1} = & \mathbf{x}_{k} + \Delta t \cdot G_{\theta}^{(f)}\left( \lbrack\mathbf{x}_{k},\mathbf{B},\mathbf{M}^{(c)}\rbrack,t_{k},\mathbf{Emb}^{(f)} \right),
\end{aligned}$}
\end{equation}

where \(t_{k} = k\Delta t\), for \(k = 0,\ldots,T - 1\). The coarse mask and both context sets are computed once and reused throughout the integration process. After \(T\) steps, the final residual is \(\widehat{\mathbf{R}} = \mathbf{x}_{T}\), and the reconstructed tactile image is

\begin{equation}\label{eq:S35}
\adjustbox{max width=.91\linewidth}{$\displaystyle \widehat{\mathbf{I}} = clip\left( \mathbf{B} + \mathbf{x}_{T} \right).$}
\end{equation}

\emph{Residual-Guided Contact Localization Loss} To supervise the upper U-Net, a contact-location mask loss is applied to the stage-one residual \(\mathbf{M}^{(c)}\). Let \(\Omega\) denote the image domain and \(C\) denote the number of image channels. The ground-truth residual magnitude and the predicted residual magnitude are defined as

\begin{equation}\label{eq:S36}
\adjustbox{max width=.91\linewidth}{$\displaystyle m^{\ast}(\mathbf{u}) = \frac{1}{C}\sum_{c = 1}^{C}\left| \mathbf{I}_{c}(\mathbf{u}) - \mathbf{B}_{c}(\mathbf{u}) \right|,\quad\widehat{m}(\mathbf{u}) = \frac{1}{C}\sum_{c = 1}^{C}\left| \mathbf{M}^{(c)}(\mathbf{u}) \right|,\quad\mathbf{u} \in \Omega.$}
\end{equation}

The binary ground-truth mask is generated by thresholding \(m^{\ast}(\mathbf{u})\):

\begin{equation}\label{eq:S37}
\adjustbox{max width=.91\linewidth}{$\displaystyle \mathbf{M}^{\ast}(\mathbf{u}) = \left\{ \begin{matrix}
1, & m^{\ast}(\mathbf{u}) > \tau, \\
0, & m^{\ast}(\mathbf{u}) \leq \tau,
\end{matrix} \right.\ $}
\end{equation}

where \(\tau = 1e - 4\) is the residual-magnitude threshold. The predicted mask is formulated as a differentiable relaxation of the same thresholding operation:

\begin{equation}\label{eq:S38}
\adjustbox{max width=.91\linewidth}{$\displaystyle \widehat{\mathbf{M}}(\mathbf{u}) = \sigma\left( \alpha\left\lbrack \widehat{m}(\mathbf{u}) - \tau \right\rbrack \right),$}
\end{equation}

where \(\sigma( \cdot )\) is the sigmoid function and \(\alpha\) controls the sharpness of the soft threshold. Thus, \(\mathbf{M}^{\ast}\) provides binary contact supervision, whereas \(\widehat{\mathbf{M}}\) denotes the predicted contact probability map.

The mask loss combines binary cross-entropy and Dice loss:

\begin{equation}\label{eq:S39}
\adjustbox{max width=.91\linewidth}{$\displaystyle \mathcal{L}_{mask} = \mathcal{L}_{BCE} + \mathcal{L}_{Dice},$}
\end{equation}

with

\begin{equation}\label{eq:S40}
\adjustbox{max width=.91\linewidth}{$\displaystyle \mathcal{L}_{BCE} = - \frac{1}{|\Omega|}\sum_{\mathbf{u} \in \Omega}^{}\left\lbrack \mathbf{M}^{\ast}(\mathbf{u})log\widehat{\mathbf{M}}(\mathbf{u}) + \left( 1 - \mathbf{M}^{\ast}(\mathbf{u}) \right)\log\left( 1 - \widehat{\mathbf{M}}(\mathbf{u}) \right) \right\rbrack,$}
\end{equation}

and

\begin{equation}\label{eq:S41}
\adjustbox{max width=.91\linewidth}{$\displaystyle \mathcal{L}_{Dice} = 1 - \frac{2\sum_{\mathbf{u} \in \Omega}^{}\widehat{\mathbf{M}}(\mathbf{u})\mathbf{M}^{\ast}(\mathbf{u}) + \epsilon}{\sum_{\mathbf{u} \in \Omega}^{}\widehat{\mathbf{M}}(\mathbf{u}) + \sum_{\mathbf{u} \in \Omega}^{}\mathbf{M}^{\ast}(\mathbf{u}) + \epsilon}.$}
\end{equation}

\emph{Tactile Feature Alignment Loss} To complement pixel-level reconstruction supervision, a tactile feature alignment loss encourages the reconstructed image to match the ground-truth image in the representation space of the pretrained tactile encoder. Let \(\mathbf{I}\) and \(\mathbf{B}\) denote the ground-truth tactile image and the background image, respectively. Given the residual state \(\mathbf{x}_{t}\) at time \(t\) and the predicted velocity \({\widehat{\mathbf{v}}}_{t}\), the reconstructed image is estimated as

\begin{equation}\label{eq:S42}
\adjustbox{max width=.91\linewidth}{$\displaystyle {\widehat{\mathbf{I}}}_{t} = \mathbf{B} + \mathbf{x}_{t} + (1 - t){\widehat{\mathbf{v}}}_{t}.$}
\end{equation}

Let \(\Phi\) denote the pretrained tactile feature encoder, with each input image represented as a single-frame sequence. The predicted and target features are defined as

\begin{equation}\label{eq:S43}
\adjustbox{max width=.91\linewidth}{$\displaystyle {\widehat{\mathbf{z}}}_{t} = \Phi\left( {\widehat{\mathbf{I}}}_{t} \right),\quad\quad\mathbf{z}^{\ast} = sg\left\lbrack \Phi\left( \mathbf{I} \right) \right\rbrack,$}
\end{equation}

where \(sg\lbrack \cdot \rbrack\) denotes the stop-gradient operation. The encoder is kept in evaluation mode with its parameters frozen throughout training, while gradients through the predicted feature branch are retained to optimize the reconstruction model. The feature alignment loss for a training sample at time \(t\) is defined as

\begin{equation}\label{eq:S44}
\adjustbox{max width=.91\linewidth}{$\displaystyle \mathcal{L}_{feat} = \left. \parallel{\widehat{\mathbf{z}}}_{t} - \mathbf{z}^{\ast} \right.\parallel_{1},$}
\end{equation}

During training, this feature loss is averaged over all samples in the mini-batch. The ablation study on the feature loss is discussed in next section.

\subsection{Additional Discussion}

We have summarized the vendor, technology, spatial resolution and temporal frequency of more existing tactile sensors in Table~\ref{tab:S4}. We can observe that vision-based tactile sensors typically offer high spatial resolution but suffer from relatively low temporal resolution and higher price. In contrast, force-based tactile sensors, regardless of their underlying transduction principles, whether piezoresistive, capacitive, magnetic, or barometric---generally exhibit lower spatial resolution but are capable of much higher temporal resolution, making them more suitable for capturing fast dynamic changes, while also being more cost-effective.

Due to hardware limitations, enhancing the spatial resolution and tactile sensing density of non-vision-based tactile sensors typically comes at the cost of increased sensing node density, extensive interconnecting wiring, and complex signal processing modules. In contrast, our proposed sparse tactile super-resolution method offers a general-purpose framework that bridges force-based and vision-based tactile sensing, effectively circumventing these hardware constraints. By leveraging only 239 physical sensing taxels that capture normal and shear force stimuli, our approach generates 76,800 vision-based tactile image pixels, achieving a super-resolution scale factor of nearly 320\ensuremath{\times} while maintaining task-level accuracy comparable to that of vision-based tactile sensors. This method endows force-based tactile sensors with high-resolution perceptual capabilities in a low-cost and efficient manner, demonstrating significant potential for equipping robots with human-like tactile perception.

\begin{table}[!htb]
\centering\caption{\textbf{Global Tactile Sensor Vendors and Technical Specifications (Research Retail Price, accessed September 9, 2026)}}\label{tab:S4}
\setlength{\tabcolsep}{1.7pt}\renewcommand{\arraystretch}{1.14}
\scriptsize
\begin{adjustbox}{max totalsize={\linewidth}{.82\textheight}}
\begin{tabular}{>{\raggedright\arraybackslash}p{0.1082\linewidth}>{\raggedright\arraybackslash}p{0.0916\linewidth}>{\raggedright\arraybackslash}p{0.1268\linewidth}>{\raggedright\arraybackslash}p{0.1164\linewidth}>{\raggedright\arraybackslash}p{0.0978\linewidth}>{\raggedright\arraybackslash}p{0.1040\linewidth}>{\raggedright\arraybackslash}p{0.1040\linewidth}>{\raggedright\arraybackslash}p{0.1786\linewidth}}
\toprule
\textbf{Vendor} & \textbf{Country} & \textbf{Technology} & \textbf{Products} & \textbf{Price range (USD)} & \textbf{Spatial resolution} & \textbf{Temporal resolution} & \textbf{Notes} \\
\midrule
\multicolumn{8}{c}{\emph{\textbf{Vision-based tactile sensors}}} \\
GelSight\textsuperscript{a} & USA & Vision-based optical elastomer & GelSight Mini; GelSight Max & \$510--\$560 & 100--400 px/cm\(^{2}\) & 25 & Micron-scale surface detail and 3D texture reconstruction \\
Meta AI DIGIT\textsuperscript{b} & USA & Vision-based optical elastomer & DIGIT; DIGIT 360 & \$350--\$360 (DIGIT); \$1200-- \$2500 (DIGIT 360) & 100--400 px/cm\(^{2}\) & 60 & Compact open research platform; multimodal 360-degree fingertip option \\
Shiyue\textsuperscript{c} & China & Vision-based optical elastomer & Lumi-Tac & \$2000--\$4000 & 100--400 px/cm\(^{2}\) & 30-60 & Compact fingertip design for fine texture and force perception \\
Xense Robotics\textsuperscript{d} & China & Optical marker-tracking & Quark N1; Photon & ~\$ 750 & 100-400 px/cm\(^{2}\) & 30-150 & Configurable high-rate sensing with SDK and simulation support \\
\multicolumn{8}{c}{\emph{\textbf{Force-based tactile sensors}}} \\
SynTouch\textsuperscript{e} & USA & Conductive Fluid & BioTac SP & \$2,500--\$5,000 & NPD & 100 & Combined pressure, vibration, temperature, and texture sensing \\
Interlink\textsuperscript{f} & USA & Piezoresistive & FSR Model 400 & \$3--\$8 & 0.8 px/cm\(^{2}\) & response \(< 3\,\mu\)s & Ultrathin two-wire sensing over roughly 0.2--20 N \\
Tekscan\textsuperscript{g} & USA & Piezoresistive & I-Scan system & \$650--\$1,900 & 1-248 px/cm\(^{2}\) & \(\leq\) 20,000 & High-density scalable pressure-distribution measurement \\
TacSense (Taishen)\textsuperscript{h} & China & Piezoresistive & Pressure modules & RFQ & 100 px/cm\(^{2}\) & 50 & Thin, flexible sensing over custom shapes and areas \\
Nengsida\textsuperscript{i} & China & Piezoresistive & FPT100/\allowbreak FPT200; flexible pressure arrays & \$14--\$20 & 2-8 px/cm\(^{2}\) & 1,000 & Custom flexible sensors and large-area pressure mapping \\
Tashan\textsuperscript{j} & China & Capacitive & TS-F-A/B/C; TS-E series & RFQ & 8--16 px/cm\(^{2}\) & 30-100 & Proximity and multidirectional force sensing on selected models \\
Xela Robotics\textsuperscript{k} & Japan & Magnetic/Hall-effect & uSkin & \$1,200--\$3,000 & 16-25 px/cm\(^{2}\) & \(\leq\) 500 & Flexible modular skin measuring normal and shear forces \\
PaXini\textsuperscript{l} & China & Magnetic/Hall-effect & PX-6AX GEN3/GEN4 & \$56--\$70 & 9-16 px/cm\(^{2}\) & \(\leq\) 1,000 & Distributed multiaxis force sensing with 0.01 N resolution \\
ReSkin\textsuperscript{m} & USA & Magnetic/Hall-effect & ReSkin & \$1--\$6 & 100 px/cm\(^{2}\) & \(\leq\) 400 & Low-cost replaceable passive skin with reusable electronics \\
Bosch\textsuperscript{n} & Germany & Barometric Pressure IC & BMP581 & \$2.6--\$3.1 /\$10--\$20 & 25 px/cm\(^{2}\) & \(\leq\) 480 & Low-noise 24-bit sensing for compact pneumatic interfaces \\
\bottomrule
\end{tabular}
\end{adjustbox}
\end{table}

\FloatBarrier \textbf{Notes.} Public USD listings are used where available; marketplace, historical, research-access, and material-cost figures are labelled. NPD means not publicly disclosed and RFQ means request for quotation. The ``px/cm\(^{2}\)'' values are approximate sampling densities; optical pixels, tracked markers, electrodes, and physical taxels are not strictly equivalent.

\textsuperscript{a}, \href{https://www.gelsight.com/product/gelsight-mini-system/}{Gelsight Mini}; \href{https://www.gelsight.com/product/gelsight-max/}{GelSight Max}; Here GelSight-series vision-based tactile sensors achieve very high optical imaging pixel density. However, the soft elastomeric gel spreads mechanical deformation. The geometric reconstruction resolution of GelSight reaches 30--100 \(\mu m\)~\citep{yuan2017_4}. However, the elastomer gel induces deformation spreading, degrading the mechanical two-point resolution to 0.5--1.0mm, corresponding to an equivalent mechanical spatial resolution of 100--400 px/cm\(^{2}\)~\citep{cong2026_72}. For the following vision-based sensors, we estimate the spatial resolution as 100-400 px/cm\(^{2}\).

\textsuperscript{b}, \href{https://www.gelsight.com/product/digit-tactile-sensor/}{DIGIT}, \href{https://github.com/facebookresearch/digit360}{DIGIT 360};

\textsuperscript{c} \href{https://caijing.chinadaily.com.cn/a/202605/15/WS6a06d433a310942cc49ac746.html}{Lumi-Tac};

\textsuperscript{d} \href{https://www.xenserobotics.com/product/367/detail/10}{Quark N1}, \href{https://www.xenserobotics.com/product/367/detail/9}{Photon};

\textsuperscript{e} \href{http://wiki.ros.org/BioTac}{BioTac}, \href{https://www.roboticscenter.ai/guides/tactile-sensor-comparison}{price survey};

\textsuperscript{f} \href{https://buyinterlinkelectronics.com/products/fsr-model-400}{Interlink FSR 400}; Here FSR 400 is a single-point resistor and 0.8 px/cm\(^{2}\) is an approximate estimate derived from array fabrication, where each individual element has the area of 1.27cm\(^{2}\).

\textsuperscript{g} \href{https://www.tekscan.com/products-solutions/systems/i-scan-system}{Tekscan I-Scan}, \href{https://www.ebay.com/sch/i.html?_nkw=tekscan+i-scan}{used listings};

\textsuperscript{h} \href{https://en.tacsense.cn/}{TacSense};

\textsuperscript{i} \href{https://www.leanstar-tech.cn/}{Nengsida/Leanstar}, \href{https://www.alibaba.com/product-detail/Leanstar-Thin-Film-Pressure-Sensor-High_1601430314419.html}{marketplace listing};

\textsuperscript{j} \href{https://www.tashantec.com/}{Tashan};

\textsuperscript{k} \href{https://xelarobotics.com/products/}{Xela uSkin}, \href{https://www.roboticscenter.ai/guides/tactile-sensor-comparison}{price survey};

\textsuperscript{l} \href{https://aifitlab.com/products/paxini-tech-px-6ax-gen3-multidimensional-tactile-sensor}{PaXini};

\textsuperscript{m} \href{https://reskin.dev/}{ReSkin};

\textsuperscript{n}, \href{https://www.bosch-sensortec.com/products/environmental-sensors/pressure-sensors/bmp581/}{BMP581}. \href{https://www.mouser.com/c/?q=BMP581}{Pricing}. Here BMP581 is a single-point sensor and 0.8 px/cm\textsuperscript{2} is an approximate estimate derived from array fabrication, where each individual element has dimensions of 2mm\(\times\)2mm;

\end{document}